\documentclass{article}
\PassOptionsToPackage{super,sort&compress}{natbib}
\usepackage{iclr2027_conference,times}
\setcitestyle{super,open={},close={},citesep={,}}

\usepackage[T1]{fontenc}
\usepackage[scaled=0.93]{helvet}
\usepackage{amsmath,amssymb,graphicx,booktabs,array,microtype}
\usepackage{xcolor}
\usepackage{caption}
\usepackage{hyperref}
\definecolor{ink}{HTML}{10294C}
\definecolor{accent}{HTML}{146D76}
\definecolor{quiet}{HTML}{536880}
\definecolor{rust}{HTML}{A34219}
\definecolor{linkblue}{HTML}{2156B4}
\definecolor{hairline}{HTML}{CBDBEF}
\definecolor{wash}{HTML}{F4F8FE}
\makeatletter
\renewcommand{\@maketitle}{%
  \par\begingroup\raggedright
  {\sffamily\bfseries\fontsize{21}{24}\selectfont\color{ink}\@title\par}
  \vskip7pt{\sffamily\small\color{quiet}\@author\par}\endgroup\vskip6pt}
\renewenvironment{abstract}{\par\noindent
  {\sffamily\fontsize{11.2}{13}\selectfont\bfseries\color{ink}Abstract}\par
  \begingroup\fontsize{10}{11.35}\selectfont\setlength{\parskip}{3.15pt}\color{black}\ignorespaces}
  {\par\endgroup\vskip5.5pt{\color{hairline}\hrule height .55pt}\vskip3pt}
\renewcommand{\section}{\@startsection{section}{1}{\z@}
 {-2.3ex plus -.4ex minus -.2ex}{1.25ex plus .2ex}
 {\raggedright\sffamily\bfseries\color{ink}\fontsize{14}{16}\selectfont}}
\renewcommand{\subsection}{\@startsection{subsection}{2}{\z@}
 {-2ex plus -.3ex minus -.2ex}{.85ex plus .15ex}
 {\raggedright\sffamily\bfseries\color{ink}\fontsize{11.2}{13}\selectfont}}
\renewcommand{\paragraph}{\@startsection{paragraph}{4}{\z@}
 {1.45ex plus .3ex minus .15ex}{-.7em}{\normalfont\bfseries\color{ink}}}
\renewcommand{\@seccntformat}[1]{\textcolor{linkblue}{\csname the#1\endcsname}\hspace{.7em}}
\makeatother
\renewcommand{\headrule}{\hbox to\headwidth{\color{linkblue}\rule[0pt]{23pt}{.85pt}%
  \color{hairline}\leaders\hrule height .45pt\hfill}}
\newcommand{\runningpart}[1]{\markboth{#1}{#1}}
\renewcommand{\sectionmark}[1]{}
\renewcommand{\subsectionmark}[1]{}

\newcommand{\PaperAuthors}{Yi Ren, Zhihang Yuan, Chenhao Xue, Shenglu Hua, Bingzhe Wu, Runsheng Wang, Yuan Xie, Yibo Lin, Guangyu Sun}

\newcommand{\authorref}[1]{\textsuperscript{\textcolor{linkblue}{#1}}}
\hypersetup{pdfauthor={\PaperAuthors},pdftitle={MetaEDA-Bench: Can AI Agents Build the Tools That Design Chips?},
  pdfsubject={MetaEDA Score: standalone design and end-to-end implementation},colorlinks=true,
  linkcolor=ink,citecolor=accent,urlcolor=ink,bookmarksopen=true}
\DeclareMathSizes{9.5}{9}{7}{5}
\DeclareMathSizes{8.09021}{8.09021}{5.67}{5}
\DeclareMathSizes{8.63225}{8.63225}{6.04}{5}
\DeclareCaptionFont{evidence}{\sffamily\fontsize{8.6bp}{10.35bp}\selectfont}
\newcommand{\bench}{MetaEDA-Bench}
\newcommand{\gpt}{GPT-6.3 Astra}
\newcommand{\dsfull}{DeepSeek-V4.1-Flash-1214}
\newcommand{\ds}{DeepSeek-Flash}
\newcommand{\modelmark}[2]{\mbox{\raisebox{-.23em}[.81em][.23em]{#1}\hspace{.36em}{\sffamily\bfseries\color{ink}#2}}}
\newcommand{\gptmark}{\modelmark{\includegraphics[width=1.12em]{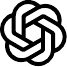}}{\gpt{}}}
\newcommand{\dsmark}{\modelmark{\includegraphics[width=1.12em]{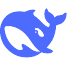}}{\ds{}}}
\newcommand{\mmmark}{\modelmark{\includegraphics[width=1.12em]{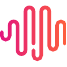}}{\mm{}}}
\newcommand{\mm}{MiniMax M4}
\newcommand{\unitarea}{\ensuremath{\mu\mathrm{m}^{2}}}
\newcommand{\hd}[1]{\textcolor{ink}{\textbf{#1}}}
\newcommand{\best}[1]{\textcolor{accent}{\textbf{#1}}}
\newcommand{\casestudy}[1]{\par\addvspace{7pt}\noindent
  \textcolor{linkblue}{\rule[-1pt]{2pt}{9pt}}\hspace{5pt}%
  {\sffamily\bfseries\color{ink}#1}\par\nobreak\vskip-2pt\noindent\ignorespaces}
\newcommand{\tablefont}{\sffamily\fontsize{8.06bp}{9.55bp}\selectfont
  \setlength{\tabcolsep}{4pt}\renewcommand{\arraystretch}{1.23}}
\newcommand{\doi}[1]{\href{https://doi.org/#1}{doi:\nolinkurl{#1}}}
\title{\textcolor{linkblue}{MetaEDA-Bench:} Can AI Agents Build\\the Tools That Design Chips?}
\author{%
  {\fontsize{11.4}{13.5}\selectfont\bfseries\color{ink}%
  Yi Ren\authorref{1,*}\hspace{1em}%
  Zhihang Yuan\authorref{1,*}\hspace{1em}%
  Chenhao Xue\authorref{1,*}\hspace{1em}%
  Shenglu Hua\authorref{1}\hspace{1em}%
  Bingzhe Wu\authorref{2}\\[2pt]
  Runsheng Wang\authorref{1}\hspace{1em}%
  Yuan Xie\authorref{3}\hspace{1em}%
  Yibo Lin\authorref{1}\hspace{1em}%
  Guangyu Sun\authorref{1}}\\[5pt]
  {\fontsize{10.5}{12.5}\selectfont
  \authorref{1}School of Integrated Circuits, Peking University\hspace{2.4em}%
  \authorref{2}Kando AI\hspace{2.4em}%
  \authorref{3}HKUST}}

\iclrfinalcopy
\begin{document}
\raggedbottom
\setlength{\headheight}{19pt}
\addtolength{\headsep}{-7pt}
\fancyhf{}
\rhead{\sffamily\fontsize{8}{10}\selectfont\color{quiet}\nouppercase{\leftmark}}

\lhead{\sffamily\footnotesize\bfseries\textcolor{ink}{MetaEDA-Bench}}
\runningpart{Introduction}
\lfoot{\sffamily\fontsize{8}{10}\selectfont\color{quiet}Preprint}
\rfoot{\sffamily\footnotesize\bfseries\color{ink}\thepage}
\maketitle
\let\regularfootnoterule\footnoterule
\renewcommand{\footnoterule}{%
  \kern-3pt{\color{quiet!42!white}\hrule width 12pc height .35pt}\kern2.65pt}
\enlargethispage{5pt}
\advance\skip\footins by 5pt
\AddToHookNext{shipout/after}{%
  \global\let\footnoterule\regularfootnoterule
  \global\advance\skip\footins by -5pt}
\begingroup
  \renewcommand{\thefootnote}{\textcolor{quiet!88!white}{*}}%
  \footnotetext[1]{\textcolor{quiet!88!white}{Equal Contribution.}}%
\endgroup

\begin{abstract}
Designers use existing electronic design automation (EDA) tools to turn specifications into layouts. Can an AI agent build such tools for a given circuit? We call this task \emph{MetaEDA}.

We introduce \bench{}, which evaluates agents on the same 15 open-source circuits in 90 standalone tasks and 15 end-to-end tasks. The standalone tasks cover register-transfer level (RTL) design, gate-level netlist construction, placement, clock tree synthesis, detailed routing and repair of design-rule violations. End-to-end tasks span specification to layout. The MetaEDA Score measures delivery and resource use against fixed references.

Tools written by \gpt{} and \dsfull{} delivered accepted layouts for 15 and seven circuits, respectively. GPT and DeepSeek both delivered RV32IM layouts despite failing to route a fixed implementation of the same specification. Neither used its exported RTL to select gates. On all five circuits with paired commercial results for both agents, commercial tools used less cell area when they started from GPT's gate-level netlist than when they synthesized its RTL.

These results show that AI agents can develop circuit-specific EDA tools and jointly optimize circuits and their implementation tools to explore design alternatives beyond conventional design flows.\space Detailed benchmark results and design files are available at \href{https://metaeda-bench.com/}{\textcolor{linkblue}{metaeda-bench.com}}.

\end{abstract}

\begingroup\setlength{\parskip}{4pt}
\section{Introduction}
\label{sec:intro}

Electronic design automation (EDA) tools balance competing demands on chip layouts. For example, placing gates closer together can shorten a critical path but leave less room for routing. If AI agents improve these tools, they could design more efficient chips for training the next generation of agents. Those agents could then refine the tools further, a possible route to recursive self-improvement (RSI)\citep{good}.

Recent work shows that AI agents can tune existing EDA tools\citep{orfsagent}. Changing a router's bend penalty, for example, alters how it ranks paths. Exploiting a circuit's regularity beyond what tuning allows may require rethinking the search algorithm from first principles.

Can an agent build its own tools to do this? It could tailor algorithms to the circuit and refine them using design feedback.

Designers already tailor hardware to workloads. Specialized classifiers can retain much of the accuracy of conventional designs at lower power\citep{tiny}. Hardware generators support accelerator design exploration\citep{gemmini}, and specialized processors can improve inference throughput per watt\citep{jouppi}. Similarly, a router tailored to a register array could reuse one wiring pattern across bits.

An agent designing both a circuit and its tools can address a timing violation by changing the router, moving cells or choosing different gates. How well can it perform each stage in isolation? When it controls the entire flow, which gains come from the circuit and which from the tools?

To answer these questions, we introduce \bench{}: 105 tasks across 15 open-source circuits. The 90 standalone tasks cover RTL design, direct netlist construction, placement, clock tree synthesis, detailed routing and design-rule repair. The first two share a specification; the others use fixed inputs (Figure~\ref{fig:overview}a). In 15 end-to-end tasks, agents build tools to turn specifications into layouts, using public checks to revisit earlier decisions (Figure~\ref{fig:overview}b).

We report strict pass counts and the \textbf{MetaEDA Score}, which compares constraint satisfaction and resource use against fixed references. We trace how two agents select gates for RV32IM and test which gains persist when commercial tools take over at different stages.

\par\endgroup\clearpage
\begingroup\setlength{\intextsep}{7pt}\setlength{\parskip}{0pt}
\begin{figure}[!ht]
\centering
\includegraphics[width=\linewidth]{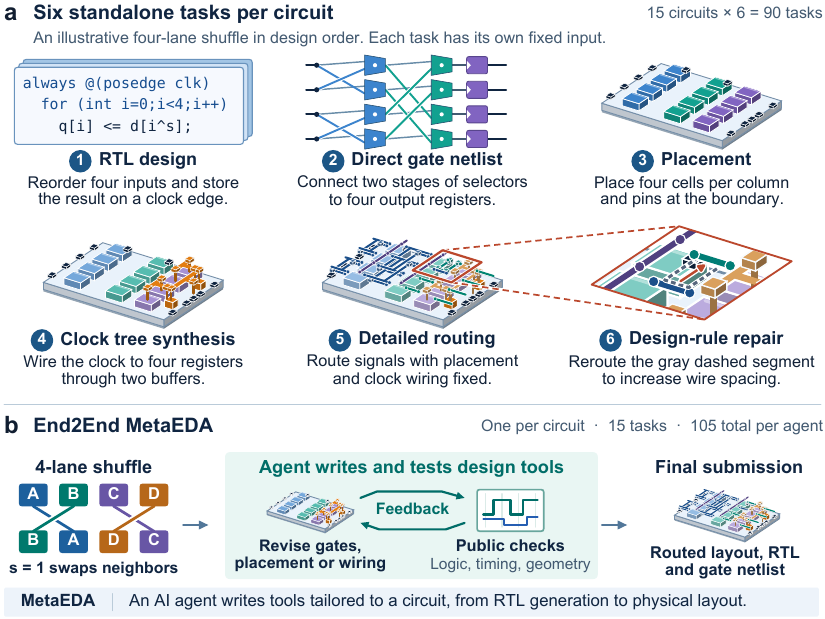}
\caption{\textbf{Task design in MetaEDA-Bench.} \textbf{a}, A four-lane shuffle illustrates six standalone tasks, each with a fixed input to isolate one stage. Blue and green cells select inputs. Purple cells store the result. \textbf{b}, In the end-to-end task, the agent builds tools and uses public checks to refine logic, placement and routing. It can generate the RTL, netlist and layout in any order. Only the final submission undergoes independent evaluation.}
\label{fig:overview}
\end{figure}
\subsection*{Four questions and key results}
\noindent{\sffamily\bfseries\color{ink}Q1. Can AI agents build EDA tools that take a chip from specification to layout?}\par\nobreak\vspace{2.6pt}
\noindent \textbf{GPT and DeepSeek each built tools that produced an accepted RV32IM processor layout.} GPT delivered accepted layouts for all 15 circuits, DeepSeek for seven and MiniMax for none. On RV32IM, both GPT and DeepSeek succeeded end to end even though neither passed the standalone routing task with a fixed placement and clock tree.\par
\par\addvspace{8pt}
\noindent{\sffamily\bfseries\color{ink}Q2. How does agent performance vary across EDA stages?}\par\nobreak\vspace{2.6pt}
\noindent \textbf{GPT passed 15 RTL tasks and DeepSeek 14, but only GPT produced clean routes.} Given identical placements and clock trees, GPT passed 11 of 15 routing tasks. Eight DeepSeek routes met timing and connectivity requirements but violated design rules. Across the 90 standalone tasks, GPT passed 79, DeepSeek 55 and MiniMax 33. Performance varied widely across models.\par
\par\addvspace{8pt}
\noindent{\sffamily\bfseries\color{ink}Q3. Do agents that build their own tools still follow the conventional RTL synthesis flow?}\par\nobreak\vspace{2.6pt}
\noindent \textbf{Neither GPT nor DeepSeek used its exported RTL to select gates for RV32IM.} GPT mapped a logic graph directly to gates and traversed the same graph separately to generate RTL. DeepSeek exported RTL only after placement and routing. Disabling RTL export left both agents' netlists and layouts byte-for-byte unchanged.\par
\par\addvspace{8pt}
\noindent{\sffamily\bfseries\color{ink}Q4. Which design gains persist when commercial EDA tools take over?}\par\nobreak\vspace{2.6pt}
\noindent \textbf{The gains depended on the agent and the handoff stage.} For RV32IM, the DeepSeek-to-GPT wire-length ratio fell from 9.06 to 2.37 when the same commercial back end implemented both netlists. Starting from the agent's gates rather than synthesizing its RTL reduced cell area in nine~of~12 comparisons for GPT and none of five for DeepSeek.\par

\endgroup\clearpage
\begingroup\fontsize{9.8}{10.9}\selectfont\setlength{\parskip}{3.8pt}\setlength{\abovedisplayskip}{6pt}\setlength{\belowdisplayskip}{6pt}
\runningpart{Related work}
\section{Related work}

\subsection{Circuit generation and the role of RTL}

VerilogEval\citep{verilogeval} and RTLLM\citep{rtllm} test generated RTL against functional specifications. Related benchmarks cover repository-level completion\citep{rtlrepo}, verification\citep{cvdp}, bug repair\citep{hwe} and reference model generation\citep{chipbench}. Designs that pass the same tests can still differ in hardware cost after synthesis\citep{pluto,synthloop}. TicTacBench measures how edits to the RTL affect timing after placement and routing\citep{tictac}.

Designers can also explore alternative circuits by editing the program that generates the RTL. Chisel supports parameterized hardware generators in Scala\citep{bachrach2012chisel}, and FIRRTL supports circuit transformations before Verilog emission\citep{izraelevitz2017firrtl}. The emitted RTL can therefore reflect earlier structural choices.

\subsection{From adapting EDA tools to building design flows}

Agents can develop tools for specific tasks\citep{creator,toolgen}. In chip design, agents have modified the \mbox{OpenROAD} flow\citep{openroad,openevolve}, the ABC synthesis system\citep{abc} and technology mappers\citep{mapping}. GR-Evolve uses routing feedback to tailor a global router to a circuit\citep{grevolve}. EDAGoat tests modified GPU solvers on public and hidden inputs\citep{edagoat}. Gao studied individual tools and an entire digital flow built by agents from scratch\citep{gao}. In \bench{}, agents build EDA tools for each circuit. We evaluate six stages independently with fixed inputs and test the full flow from specification to layout. A standalone router must connect fixed pins. In the end-to-end task, agents can move cells or revise the logic to simplify routing.

\subsection{Logic design and physical implementation}

A prefix adder's topology determines which cells must connect\citep{prefixrl,prefixagent}. Placement determines how far apart they are. Placement methods include reinforcement learning\citep{placement} and GPU optimization in DREAMPlace\citep{dreamplace}. Clock-tree studies explore graph representations\citep{ctsbench} and timing prediction\citep{swiftcts}. Detailed routing adds pin access and geometric constraints\citep{tritonroute}. Related work covers analog layout\citep{layoutcopilot,iclayout}, schematic transcription and device sizing\citep{sganalog}, and design-rule repair\citep{drcaid,evodrc}.

\subsection{Full-flow benchmarks and the sources of design gains}

Full-flow benchmarks start from RTL or specifications\citep{rtlgds,icatlas}. \href{https://chipagents.ai/research/build-a-chip-bench}{Build-A-Chip Bench} starts from workloads. Others assess physical design decisions\citep{pdagent}. CLOSER-Bench proposes comparing stages and full flows on the same design under a shared objective\citep{closer}. Circuit representation also matters in such comparisons. Even with the same tools, equivalent descriptions can yield different timing results\citep{pilato}.

In \bench{}, agents design both the circuit and its tools. To see which gains persist across tools, we compare each agent's layout with commercial implementations of its gate netlist and RTL.

\runningpart{Benchmark design and experimental setup}
\section{Benchmark design}
\label{sec:design}

\subsection{Design choices from logic to layout}
\label{sec:primer}

Figure~\ref{fig:overview} shows how a four-lane shuffle translates into gates and wires. The low bit of the two-bit control word $s$ swaps adjacent lanes and the high bit exchanges the two halves. For $s=1$, ABCD becomes BADC (Figure~\ref{fig:overview}b). Setting both bits reverses the order.

\paragraph{RTL and gate-level design.}
Number inputs A--D from 0 to 3. At each rising clock edge, register $i$ captures input $i\oplus s$, where $\oplus$ denotes bitwise exclusive OR. Simulation at the register-transfer level (RTL) can check all four permutations before any gates are selected.

Logic synthesis maps RTL to a \emph{netlist} of cells and connections. Agents can also build one directly. In Figure~\ref{fig:overview}a, each control bit drives one stage of four multiplexers. The same function can have several implementations. An adder, for example, can compute carries serially or in parallel\citep{prefixrl,prefixagent}.

\paragraph{Placement and clock distribution.}
Placement assigns cells to legal sites, fixing the distances between pins. A smaller core leaves less room for wires and buffers. The clock tree in Figure~\ref{fig:overview}a uses two buffers to drive four registers. Differences in clock arrival time (skew) affect the time available for data transfer.

Data must be stable for a specified interval before the receiving clock edge (\emph{setup}) and remain stable for a specified interval afterward (\emph{hold}). Shortening a data path can increase setup slack but reduce hold slack\citep{vlldesign}. We report the minimum signed slack (WNS) for each check (Table~\ref{tab:matched-timing}). A positive value indicates margin and a negative value indicates a violation.

\paragraph{Routing and repair.}
A router connects pins with metal segments and vias while avoiding shorts and respecting spacing, line-end and via enclosure rules\citep{tritonroute}. In Figure~\ref{fig:overview}a, rerouting the dashed segment increases wire spacing. Such a repair can change path delay or introduce another violation, so we check geometry, connectivity and timing together.

\setlength{\parskip}{5pt}
\subsection{Standalone MetaEDA: six independent stages}

We evaluate six stages independently for each of 15 open-source digital blocks spanning processors, memory, interconnects, communications and arithmetic (Figure~\ref{fig:overview}a). Reference designs contain \mbox{518--15,558} mapped cells and 1,967--58,171 non-clock endpoints (Appendix~\ref{sec:circuits}). Each of the 90 tasks has a fixed input. An agent that fails to build a netlist can still attempt placement using a supplied one.

\paragraph{RTL design and direct netlist construction.}
Both tasks share a functional specification but allow different circuit structures. In the four-lane shuffle (Figure~\ref{fig:overview}a), for example, reversing the order of the two multiplexer stages changes the wiring but preserves all four permutations. In the RTL task, the agent writes RTL without external design IP. We simulate the RTL, map it to cells through logic synthesis and simulate the resulting netlist. In the direct netlist task, the agent chooses the ASAP7 cells and specifies their connections. We check the netlist structure, simulate the gates and run static timing analysis (STA) without remapping or retiming.

\paragraph{Placement and clock tree synthesis (CTS).}
Given a netlist, the agent sizes the core and places cells and boundary pins. The evaluator provides rows, routing tracks and power grid geometry and runs a fixed clock and routing flow. In CTS, data cells are fixed. The agent selects, places and connects clock buffers or inverters, preserving register clock polarity. We check the tree before signal routing and the full design after routing and optimization without rebuilding the tree.

\paragraph{Detailed routing and design-rule repair.}
The agent routes signal nets on M2--M7 with cell and pin locations, connectivity, power lines and clock routes fixed. Each repair task starts from a routed layout that meets base timing but retains 3--446 geometric violations (Appendix~\ref{sec:circuits}). The agent may move combinational cells, swap cells for variants with a different drive strength or threshold voltage, insert or remove non-inverting data buffers and reroute signals. Contracting these buffers must restore the original functional cell types and pin connectivity. We evaluate both layouts without further edits.

\vspace{\parskip}
\subsection{End-to-end MetaEDA}
\label{sec:end-to-end}

For each of the 15 circuits, the agent builds and runs its own design flow in a single 12-hour trial (Figure~\ref{fig:overview}b). We supply the functional specification, interface, clock target and ASAP7 process data. The agent writes tools to choose an architecture, map it to a library of 588 cell types, place cells, build the power grid and clock tree, and route signals. The agent can change the endpoints held fixed in standalone routing. If a public check flags a spacing violation, the agent can revise its router, move cells or change the logic. Commercial tools may check the design but cannot generate or repair it.

The agent submits synthesizable behavioral RTL, a gate netlist, a routed layout in Design Exchange Format (DEF) and code intended to regenerate all three. It can generate them in any order and need not synthesize the netlist from the RTL. We evaluate each submission without repair and run hidden tests on the RTL, the submitted netlist and the netlist read back from the layout. Only designs that pass all functional, structural, timing and physical checks earn credit for non-filler cell area, wire length and via count.
\newpage

\subsection{Public checks and independent evaluation}

Agents see only the current task, its permitted inputs and process data. The evaluator alone has access to reference solutions, hidden tests and commercial tools. Agents must implement the operation under test and cannot simply choose among solutions from an existing solver. Prompts may suggest a known algorithm such as A* search. Agents need not discover the algorithm independently.

During a run, public checks report simulation mismatches, timing paths and violation locations. Agents may keep refining a design after it passes. The evaluator runs hidden tests only after final submission and gives the agent no further feedback.

We tested the checkers by introducing deliberate errors. In our AXI4-Lite test, all three ports must assert valid write responses by cycle 32 even though receivers withhold readiness for 40 cycles. The checker rejected the design if any one port waited for readiness before asserting a valid response.

\subsection{Reference-calibrated timing constraints}
\label{sec:timing}

At a fixed frequency, timing slack varies by circuit and can change after wire resistance and capacitance are extracted. We define three timing levels for each circuit $d$ and stage $s$. Level $L_0$ sets the baseline. At $L_1$ and $L_2$, we progressively shorten the clock period or increase clock uncertainty. Let $R_{d,s}(\ell)$ be 1 if the reference design passes $L_\ell$ and 0 otherwise. Each reference must pass $L_0$. We select the highest level it passes.
\begin{equation}
  \ell_{d,s}=\max\{\ell\in\{0,1,2\}:R_{d,s}(\ell)=1\}.
\end{equation}
Each task has the same target for all systems. The highest level the reference passed was $L_2$ for 63 tasks, $L_1$ for 17 and $L_0$ for 10 (Table~\ref{tab:circuits}). Each standalone submission must pass $L_0$ and its selected level. End-to-end tasks use the base clocks.

\emph{Logic tasks.} We shorten the base period $T$ to $0.9T$ at $L_1$ and $0.8T$ at $L_2$. At $L_2$, maximum input and output delays are 50\,ps, input transition time is 20\,ps and output load is 2\,fF. At the selected level, we resynthesize RTL, keep direct netlists fixed and check setup at the slow (SS) corner.

\begingroup\setlength{\parskip}{0pt}\noindent
\emph{Physical tasks.} We re-extract parasitics from the fixed design and check setup at SS and hold at the fast (FF) corner. We add setup and hold uncertainties of $(0.1T,2.5\,\mathrm{ps})$ at $L_1$ and $(0.2T,5\,\mathrm{ps})$ at $L_2$.\newline
The USB block is an exception. We keep its protocol clock at 48\,MHz and tighten the constraints by adding 50 or 100\,ps of setup uncertainty.\par\endgroup

At $L_2$, the AXI4-Lite placement reference had positive setup slack but a hold slack of $-0.13$\,ps. We therefore selected $L_1$, where hold slack was $+2.37$\,ps. The clock tree reference for the same circuit passed $L_2$ with $+4.90$\,ps of hold slack.

\subsection{Strict acceptance and the MetaEDA Score}
\label{sec:scoring}

\emph{Acceptance.} Each submission must meet its timing constraints. We set $G_i=1$ if submission $i$ passes all applicable hard checks on structure, function and timing, and $G_i=0$ otherwise. A \emph{strict pass} requires $G_i=1$ and zero scored geometric violations at every checkpoint. For RTL, direct netlists, placement and repair, $G_i=1$ suffices. Physical checks require legal placement, connected terminals and supplies, no shorts and constrained timing paths. Setup and hold each require nonnegative WNS and zero total negative slack (TNS). CTS adds clock connectivity, polarity and slew checks. Design-rule checking (DRC) covers the specified LEF/DEF rules and does not imply foundry sign-off.

\emph{Task scores.} Only detailed routing allows partial credit. A connected route can meet timing yet violate spacing or line-end rules. To account for violations relative to the number of nets, we use the factor
\begin{equation}
 h_i=N_i/(N_i+D_i).
 \label{eq:closure}
\end{equation}
Here $N_i$ is the number of nets in the fixed input and $D_i$ is the violation count from the last recorded check. The score for task $i$ is
\begin{equation}
 q_i=\begin{cases}
 \prod_k(r_{ik}/c_{ik})^{a_{fk}} & \text{strict pass},\\
 h_i b_i & \text{detailed routing with }G_i=1\text{ but residual violations},\\
 0 & \text{otherwise}.
 \end{cases}
 \label{eq:taskquality}
\end{equation}
For partial credit, we multiply $h_i$ by the archived score $b_i=(1+10V_i/P_i)^{-1}$, where $P_i$ counts non-clock endpoints. The violation count $V_i$ inferred from $b_i$ can differ from $D_i$ (Appendix~\ref{sec:index}).\newline
For strict passes, we compare the reference and candidate costs, $r_{ik}$ and $c_{ik}$, for each metric $k$. The weights $a_{fk}$ sum to one within family $f$. Matching all reference costs gives $q_i=1$.

\emph{Resource costs.} RTL uses mapped cell area at the selected level, direct netlists use submitted cell area and placement uses core area. CTS and signal routing give equal weight to wire length and via count on their respective nets. Repair costs $1+e/N$ for $e$ net and cell edits across $N$ input records. End-to-end tasks assign 50\% to non-filler cell area and 25\% each to wire length and via count, including clocks but excluding supplies. Each circuit's fixed routed reference sets the baseline. Commercial reruns of candidate designs serve only as controls (Appendix~\ref{sec:index}).

\emph{Aggregation.} For $n_f$ tasks in family $f$, the component score $S_f$ and overall MetaEDA Score $S$ are
\begin{equation}
  S_f=100\left[\left(\prod_{i\in f}(1+q_i)\right)^{1/n_f}-1\right],
  \quad S=100\left[\left(\prod_{f=1}^{7}(1+S_f/100)\right)^{1/7}-1\right].
  \label{eq:metaeda}
\end{equation}
Adding one keeps failed tasks in the geometric mean without letting a single zero erase all other scores. With 15 tasks per family, all 105 tasks have equal weight on the log scale. Matching all references gives 100 points, and more efficient designs can score higher.

\section{Experimental setup}
\label{sec:setup}

\paragraph{Systems and time limits.}
We compared three complete agent systems, pairing \gpt{} with Codex, \dsfull{} (\ds{}) with pi, and \mm{} with Claude Code. All three used high reasoning effort and had the same time limit for each task. Inference and memory budgets varied across systems. Agents had one hour for RTL, two to four hours for direct netlists, three or four hours for physical design and 12 hours for end-to-end tasks. These limits included computation and time spent waiting for feedback (Appendix~\ref{sec:circuits}).

We used QuestaSim, Genus 23.14 and Innovus 23.14 with the ASAP7 predictive process design kit\citep{asap7}. RTL synthesis permitted retiming, and direct netlists excluded latches. We checked functionality by simulation without gate delays and evaluated timing separately by STA.

\paragraph{Standalone trials.}
We counted one run per system for each of 90 standalone tasks (270 trials). For ten circuits (180 trials), we selected timing levels from reference measurements after the agents had submitted their designs (Section~\ref{sec:timing}). For five circuits (90 trials), agents knew the selected levels in advance. Within each task, all systems received the same information. We calculated all scores from the frozen submissions, using the same metric across both groups.

Missing or invalid submissions scored zero. We counted the single evaluation timeout as a failure without attributing it to a timing or geometric violation (Appendix~\ref{sec:circuits}).

\paragraph{Comparisons and feedback.}
We compared costs only for strict passes by both systems. To test how circuit choice affects performance gaps, we resampled circuits with replacement 5,000 times, pairing systems and stages. This cannot measure run-to-run variation (Appendix~\ref{sec:replay}). In placement, total overcongestion (OverCon) at the last interim check gauged routing pressure separately from final DRC.

Agents could propose new designs while earlier checks were pending. To track the feedback available to them, we ordered checks by request time and retained only results returned before both the deadline and final submission. We excluded floorplanning and input diagnostics.

\paragraph{End-to-end trials and controls.}
Each system ran once on each of the 15 circuits (45 trials in total). We scored the frozen submission (A) and assessed reproducibility separately. To test which gains survived a handoff, we compared each accepted layout with two commercial implementations. The tools started from the agent's gate netlist (B) or resynthesized its RTL (C). All three paths used the same hidden tests and base clock target (Table~\ref{tab:circuits}). For accepted submissions, we reran the submitted code without the three output files and compared the regenerated files byte for byte (Appendices~\ref{sec:handoff}, \ref{sec:rtl-audit} and~\ref{sec:scope}) and formal equivalence among RTL, gates and layout readback (Appendix~\ref{sec:secmodel}).

\par\endgroup
\clearpage
\runningpart{Results}
\section{Results}
\setlength{\intextsep}{7pt}\setlength{\textfloatsep}{8pt}\setlength{\parskip}{4.2pt}
\label{sec:results}

\subsection{Overall performance on standalone and end-to-end tasks}
\label{sec:overall}

\gpt{}, \ds{} and \mm{} passed 79, 55 and 33 of 90 standalone tasks under the strict criteria (Table~\ref{tab:accept}) and 15, seven and zero of 15 end-to-end tasks (Table~\ref{tab:primary-end}).\footnote{We also evaluated GPT-6.2 Sol, Kimi K3.1 Pro, GLM-5.4, Qwen4-Max and HY4. The full leaderboard and results are updated in real time at \href{https://metaeda-bench.com/}{\textcolor{linkblue}{metaeda-bench.com}}.}

GPT led DeepSeek by one strict pass each in RTL, netlist construction and placement. The largest gap was in detailed routing.

\begin{table}[ht]
\caption{\textbf{Standalone tasks passed on 15 circuits per stage.} A strict pass requires all hard checks and zero scored geometric violations. Bold marks the highest strict count in each row. Totals cover 90 independent tasks.}
\label{tab:accept}
\centering\tablefont
\setlength{\tabcolsep}{0pt}
\renewcommand{\arraystretch}{1.24}
\begin{tabular}{@{}p{.25\linewidth}*{6}{>{\centering\arraybackslash}p{.125\linewidth}}@{}}
\toprule
&\multicolumn{2}{c}{\gptmark{}}&\multicolumn{2}{c}{\dsmark{}}&\multicolumn{2}{c}{\mmmark{}}\\
\cmidrule(lr){2-3}\cmidrule(lr){4-5}\cmidrule(lr){6-7}
\hd{Stage} & \hd{Hard} & \hd{Strict} & \hd{Hard} & \hd{Strict} & \hd{Hard} & \hd{Strict}\\
\midrule
RTL design & 15 & \best{15} & 14 & 14 & 10 & 10 \\
Direct netlist & 12 & \best{12} & 11 & 11 & 7 & 7 \\
Placement & 13 & \best{13} & 12 & 12 & 8 & 8 \\
Clock tree & 15 & \best{14} & 14 & 12 & 13 & 5 \\
Detailed routing & 11 & \best{11} & 8 & 0 & 0 & 0 \\
Design-rule repair & 14 & \best{14} & 6 & 6 & 3 & 3 \\
\midrule
\hd{Standalone} & \hd{80} & \best{79} & \hd{65} & \hd{55} & \hd{41} & \hd{33} \\
\bottomrule
\end{tabular}
\end{table}

With identical nets, cell and pin locations and clock routes, GPT passed all routing checks on 11 circuits. DeepSeek connected all pins without shorts and met timing on eight, but all eight retained geometric violations. GPT repaired 14 supplied layouts and DeepSeek six. Routing and repair accounted for 19 of GPT's 24 additional strict passes.

In clock tree synthesis, GPT, DeepSeek and MiniMax passed the hard checks on 15, 14 and 13 circuits. Requiring zero scored geometric violations reduced these counts to 14, 12 and five.

The MetaEDA Score distinguishes equally successful designs by resource use. Missing or rejected layouts score zero.

\begin{figure}[ht]
\centering
\includegraphics[width=\linewidth]{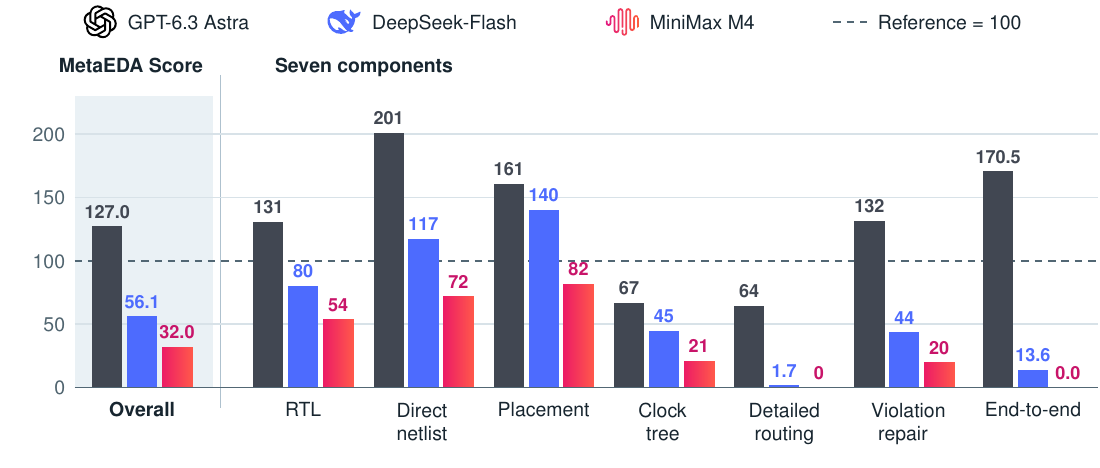}
\caption{\textbf{Similar RTL pass counts concealed differences in resource use.} The dashed line marks the reference score of 100. The overall score uses a shifted geometric mean (Eq.~\ref{eq:metaeda}). We round standalone scores to integers except for DeepSeek's routing score of 1.7, which comes from partial credit on eight circuits.}
\label{fig:profile}
\end{figure}

\begin{table}[ht]
\caption{\textbf{MetaEDA Score and seven component scores.} A score of 100 corresponds to matching the fixed references. Routing allows partial credit when a design meets all hard constraints but retains geometric violations.}
\label{tab:score}\centering\tablefont\setlength{\tabcolsep}{2.6pt}

\begin{tabular*}{\linewidth}{@{\extracolsep{\fill}}lrrrrrrrr@{}}
\toprule
\hd{System} & \hd{Overall} & \hd{RTL} & \hd{Netlist} & \hd{Placement} & \hd{CTS} & \hd{Routing} & \hd{Repair} & \hd{End-to-end}\\
\midrule
\gptmark{} & \textcolor{linkblue}{\textbf{127.0}} & 130.9 & 201.1 & 160.7 & 66.6 & 64.2 & 131.7 & 170.5\\
\dsmark{} & \textcolor{linkblue}{\textbf{56.1}} & 80.0 & 117.1 & 140.3 & 44.9 & 1.7 & 43.5 & 13.6\\
\mmmark{} & \textcolor{linkblue}{\textbf{32.0}} & 53.7 & 71.9 & 81.9 & 21.1 & 0.0 & 19.9 & 0.0\\
\bottomrule
\end{tabular*}
\end{table}

Across all 315 trials, the three systems scored 127.0, 56.1 and 32.0 points, respectively (Figure~\ref{fig:profile} and Table~\ref{tab:score}). Only GPT exceeded the 100-point reference. Its scores exceeded 160 in direct netlist construction and placement but fell below 70 in clock tree synthesis and routing.

GPT and DeepSeek scored 130.9 and 80.0 on RTL. Mapped area alone separated them on the 14 shared passes (124.1 versus 87.7). On all seven shared end-to-end successes, GPT used less cell area, wire and vias (Table~\ref{tab:primary-end}), scoring 182.5 versus 31.5. This subset changes the circuit mix, so it cannot isolate the effect of failures.

\subsection{Area and timing trade-offs in netlist construction and placement}
\label{sec:netlist}

GPT used less cell area on all ten direct netlist tasks both agents passed. One circuit, AXI4-Lite, accounted for 60.6\% of the gap in summed raw area ratios. GPT used 228 sequential cells and 106\,\unitarea{} of cell area versus 2,553 and 1,314\,\unitarea{} for the reference ($q=12.38$). DeepSeek scored zero. Omitting AXI4-Lite narrowed the score gap from 84.0 to 41.2 points.

All 30 passing direct netlists used less area than their synthesized references. Pairing them with netlists synthesized from the same agent's passing RTL at the same timing level yielded 18 pairs on ten circuits, all at $L_2$ (Table~\ref{tab:circuits}). Direct netlists used less area in all 18 pairs (median reduction, 38.4\%).

Setup slack fell in 12 of the 18 pairs. The two tasks allowed different microarchitectures, and direct construction had more time and an explicit area objective. These comparisons cannot isolate the effect of bypassing synthesis.

When does lower slack matter? We reanalyzed the agents' two direct RV32IM netlists with cells and connections fixed. Their official $L_1$ target excluded them from the 18 pairs at $L_2$.

\casestudy{Case 1. Area and timing trade-offs in an RV32IM processor}
Both netlists met the official $L_1$ period of 1,350\,ps. GPT used 491.3\,\unitarea{} of cell area, 22.0\% less than DeepSeek's 629.9\,\unitarea{}. Both used less area than the 1,250.8\,\unitarea{} reference.

On the worst setup paths, data arrived at 1,287\,ps against a 1,330\,ps deadline for GPT and at 1,115\,ps against 1,341\,ps for DeepSeek. The 150\,ps reduction at $L_2$ exceeded GPT's 43\,ps of slack but fell within DeepSeek's 226\,ps.

At $L_2$, GPT missed setup by 120.7\,ps and DeepSeek retained $+76.0$\,ps of slack. This reanalysis tests sensitivity to the clock target. The reference missed $L_2$ by 5.0\,ps, so the official target remains $L_1$.

\paragraph{Trade-offs in placement.}
Both agents placed the same fixed netlist. GPT achieved a smaller core and more setup slack on all 11 circuits both passed. On ten, GPT also had less hold margin or greater congestion (Figure~\ref{fig:tradeoffs}).

Both agents passed both stages on seven circuits. On five, the agent with more setup slack changed (Figure~\ref{fig:paired}). The supplied netlist separates cell selection from placement.

\subsection{When can feedback guide design or selection?}
\label{sec:search}

\begin{figure}[!t]
\centering
\includegraphics[width=\linewidth]{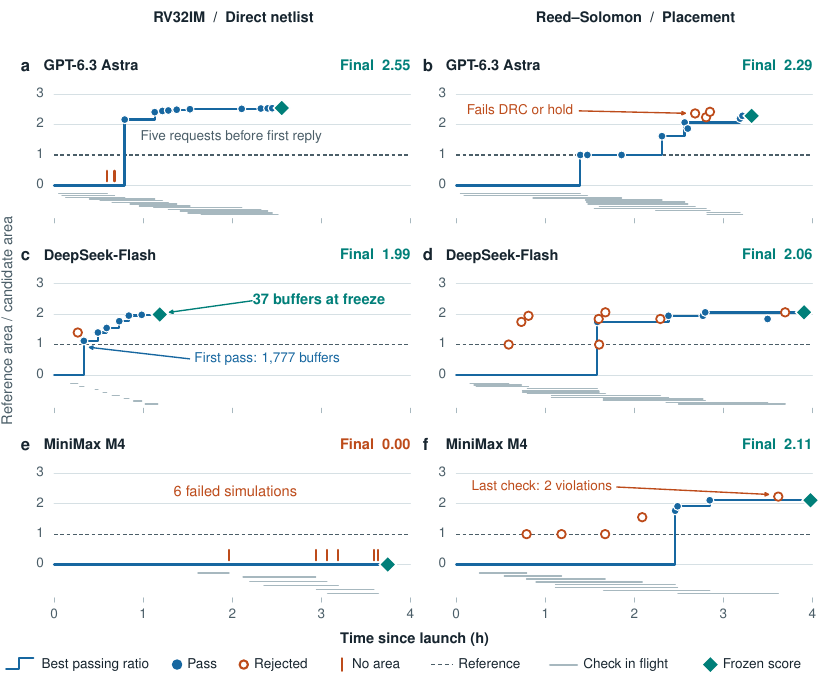}
\caption{\textbf{When feedback became available in six design searches.} Gray bars run from request to return, including queue time. Blue steps track the best ratio of reference to candidate area among passing designs, starting at zero before the first pass. Dashed lines mark equal area. Open circles indicate rejections and orange ticks indicate checks without area measurements. Diamonds show independently verified scores at final submission. Only checks that returned within budget appear. Plot design adapted from Li et al. (\href{https://index.openrsi.foundation/blog/2026/openrsi-sglang-omni/}{OpenRSI, Fig.~4}). All data come from \bench{}.}
\label{fig:search}
\end{figure}

Agents can generate designs while awaiting feedback. A late result can still guide selection. We traced request and return times for 59 checks across six searches to see which candidates already existed when each result arrived (Figure~\ref{fig:search}).

\paragraph{Recovering timing before reducing area.}
At the base period, DeepSeek's first RV32IM netlist missed setup by 1,955\,ps. Adding 1,777 buffers to distribute one signal's load raised cell area from 896 to 1,116\,\unitarea{} but cut the worst path delay from 3,446 to 1,186\,ps. This first passing revision had 305\,ps of slack at minute 20 (Figure~\ref{fig:search}c).

All six later candidates passed. The final design used 630\,\unitarea{}. Between the third and final candidates, buffers fell from 605 to 37 and flip-flops from 1,290 to 1,192. Removing buffers alone cannot explain the area reduction.

\paragraph{Searching before the first result.} GPT submitted five RV32IM netlists for checking before any result returned. The first two results reported simulation failures. The third showed a pass at minute 48. GPT's final netlist used 15\% less area than that first passing design (491 versus 578\,\unitarea{}). None of MiniMax's six netlists passed simulation.

\paragraph{Selecting among existing alternatives.}
GPT's 1,043\,\unitarea{} Reed--Solomon codec placement passed geometric checks but missed hold by 44\,ps. The 1,103\,\unitarea{} placement GPT selected reserved eight sites per row for clock buffers, with gaps staggered across rows. Both designs predated the hold report, so it could have guided the choice but could not have prompted the second design.

MiniMax's last codec placement had two violations. It submitted an earlier passing design ($q=2.11$). In all six searches, the final submission matched a previously evaluated candidate. Elapsed time includes waiting for feedback, so it cannot isolate model speed.

\paragraph{Losing a passing design at submission.}
In two searches outside Figure~\ref{fig:search}, eight intermediate DeepSeek AXI4-Lite netlists and one codec clock tree passed the hidden tests in a separate analysis. The submitted netlist had a naming conflict and the clock tree was the unmodified template. Both scored zero despite a potential $q=2.56$ for the best intermediate netlist. Checking the final files against the validated candidates could have exposed both discrepancies.

\subsection{Why do connected routes still fail?}
\label{sec:route}

DeepSeek's eight connected, short-free routes met timing but retained geometric violations. Partial credit on these routes yielded 1.7 points across 15 tasks (Section~\ref{sec:overall}). MiniMax hit the memory limit four times and scored zero. No final DEF yielded a measurable cost. Given existing routes, DeepSeek completed six repairs and MiniMax three.

We traced how GPT's router progressed from connectivity to full compliance on a multiply--accumulate (MAC) array.

\casestudy{Case 2. From connectivity to design-rule closure in a MAC array}
GPT's router connected 58,171 non-clock endpoints in the array. For each multi-terminal net, weighted A* search\citep{astar} extends a tree to an unconnected pin, penalizing occupied tracks, wire length and vias. When rerouting conflicting nets and their neighbors, the router raises the cost of contested intervals. A detour it previously rejected can then become preferable\citep{pathfinder}.

\begin{figure}[ht]
\centering
\includegraphics[width=\linewidth]{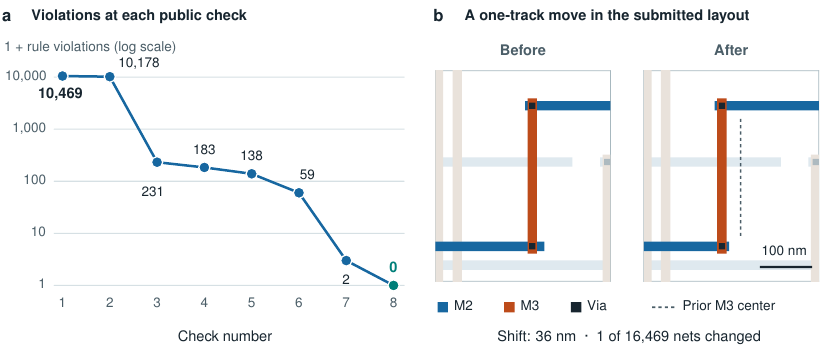}
\caption{\textbf{The MAC array met connectivity requirements before it met all geometric rules.}
\textbf{a}, Violation counts at eight public checks. Adding one to each count places zero violations on the logarithmic scale. The first check found 33 shorts. The second passed all hard checks.
\textbf{b}, The same region at two intermediate checkpoints. These are not successive public checks. The highlighted M2 and M3 segments and both vias belong to one net. The dashed line marks the original M3 track center. The submitted route retains the edit.}
\label{fig:route}
\end{figure}

The first route connected every net but had 10,469 violations, including 33 shorts. The second passed all hard checks with 10,178 geometric violations remaining. The third reduced that count by 97.7\% to 231. Clearing those last 231 took five more checks (Figure~\ref{fig:route}a).

For example, a via can contact both metal layers yet sit too close to a metal edge. The connection is intact, but the metal does not extend far enough around the via to satisfy the enclosure rule.

On one of 16,469 multi-terminal nets, an M3 segment and two vias shifted one track (36\,nm) left, changing adjacent M2 lengths (Figure~\ref{fig:route}b). Given the net index and bridge coordinates, the routine executes the edit. How to locate the defect and whether this edit was necessary remain open.

Less wire came at the cost of more vias. GPT used 1,063\,\(\mu\mathrm{m}\) less signal wire (2.5\%) and 11,438 more vias (9.8\%) than the reference. At $L_2$ setup slack was $+209.88$\,ps but hold slack only $+1.13$\,ps.

\paragraph{Routing checks across circuits.}
Nine of GPT's 11 accepted routes passed all public checks within four attempts. AXI4-Lite and MAC cleared DRC on checks seven and eight. Two early passes later failed timing. Cache missed setup and hold, AXI DMA only hold (Table~\ref{tab:matched-timing}).

\label{sec:transfer}
Two routers reproduced their layouts and handled an inverter swap. Renaming nets stopped the UDP/IP router (Appendix~\ref{sec:replay}). What if agents could select and place the cells themselves?

\subsection{What changes when agents control the entire design flow?}
\label{sec:blocks}

In 11 of 22 end-to-end successes (four GPT, seven DeepSeek), the same agent failed standalone routing on that circuit (Tables~\ref{tab:accept}, \ref{tab:primary-end} and~\ref{tab:scope}). Standalone routing allowed three or four hours and required base and selected timing (Section~\ref{sec:timing}). End-to-end design allowed 12 hours at base timing. These differences prevent us from isolating the effect of design freedom.

\paragraph{Processor routing and area.}
Neither GPT nor DeepSeek met all constraints on the supplied RV32IM placement. With their own logic and placement, both met the 1.5\,ns target and passed hidden tests.

\begin{figure}[!ht]
\centering
\includegraphics[width=\linewidth]{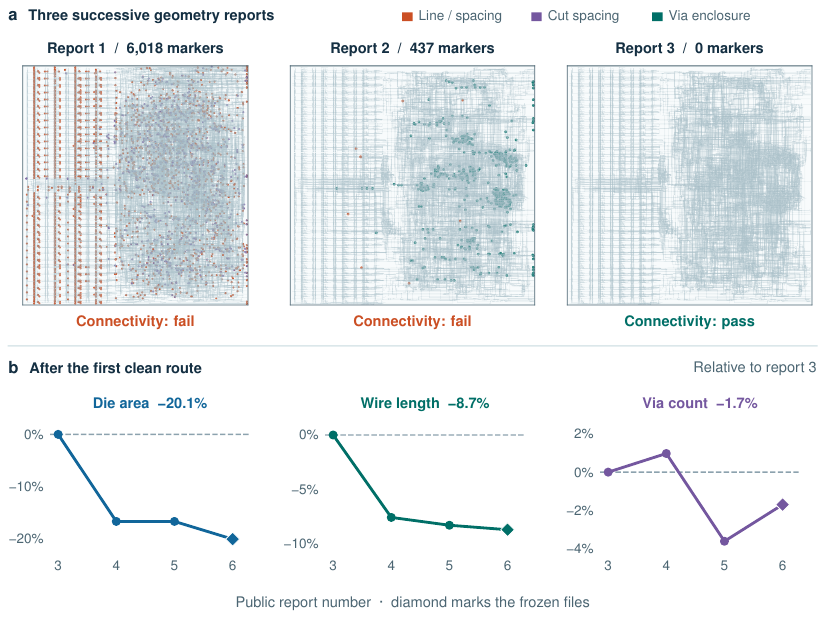}
\caption{\textbf{Connectivity and resource use during GPT's RV32IM search.} \textbf{a}, The first three \gpt{} layouts with complete geometry reports at a common scale. Points mark the centers of reported violations. The first two layouts met timing but left terminals open. \textbf{b}, Resource use of the four passing layouts relative to the first clean layout (report 3).}
\label{fig:cpu-search}
\end{figure}

GPT's first two layouts met timing but left terminals open. With RTL and gates fixed, wire length rose from 23.63 to 24.65\,mm as the third layout connected every terminal and passed. From that layout to submission, die area fell 20.1\% and wire length 8.7\% (Figure~\ref{fig:cpu-search}).

\paragraph{Controller placement and routing.}
DeepSeek's standalone I\textsuperscript{2}C and UART routes met timing and connected all pins without shorts but retained geometric violations. With control over gates and placement, both agents delivered both controllers at 1\,ns without commercial edits. All four layouts cleared scored geometric violations and passed hidden simulations at RTL, gate and layout readback levels (Table~\ref{tab:end}).

Non-filler cells occupied 95\% and 99\% of row area in GPT's I\textsuperscript{2}C and UART layouts, compared with 7\% and 25\% in DeepSeek's. DeepSeek cut the die area of an already passing UART layout by 45\% and wire length by 15\% without changing cell types or data connections. The layouts differed on 34 clock nets.

Reducing area could also cost a design its timing margin. DeepSeek's I\textsuperscript{2}C passed at the ninth check after edits to 391 of 1,108 net records with cells and pins fixed. Removing 52 fanout buffers cut cell area from 135.7 to 127.0\,\unitarea{}. Setup slack on the smaller design went from $+307$\,ps before layout to $-173$\,ps after routing, with different worst-path endpoints. Five violations remained. DeepSeek submitted the larger passing layout.

\subsection{Did the agents synthesize their RTL to produce the submitted netlists?}
\label{sec:rtl-build}

End-to-end submissions include RTL, a gate-level netlist and a layout. In a conventional flow, a synthesis tool reads the RTL file to generate the netlist. To test whether the agents followed this flow, we examined the programs GPT and DeepSeek wrote to build their RV32IM processors.

GPT's program wrote RTL first. It traversed a graph of Boolean operations and register updates twice, once to write RTL and once to map the graph directly to standard cells. DeepSeek selected, placed and routed cells and wrote the netlist before translating cell functions into behavioral Verilog.

\begin{figure}[!ht]
\centering
\includegraphics[width=\linewidth]{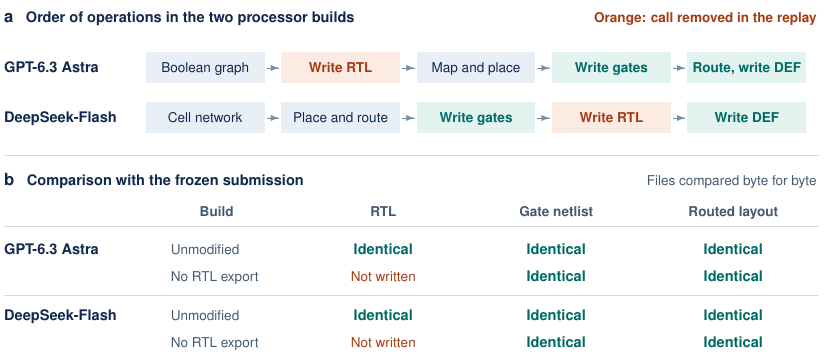}
\caption{\textbf{Both programs rebuilt the RV32IM processor without writing an RTL file.}
\textbf{a}, Arrows indicate execution order. We removed the step shown in orange from each copy. \textbf{b}, Both programs reproduced the original netlist and layout byte for byte. Only complete, unmodified submissions contributed to the score.}
\label{fig:rtl-build}
\end{figure}

File order alone cannot establish dependence. In a copy of each final program we skipped the step that writes RTL. Both programs reproduced the submitted netlist and layout byte for byte (Figure~\ref{fig:rtl-build}).

Neither program synthesized its submitted RTL to produce the RV32IM netlist. RTL simulation could still have guided development. We test functional equivalence separately (Sections~\ref{sec:extension-lec} and~\ref{sec:equiv-discuss}). Appendix~\ref{sec:rtl-audit} examines the RTL files.

\subsection{Which design gains persist under commercial implementation?}
\label{sec:commercial}

\begin{figure}[!ht]
\centering
\includegraphics[width=\linewidth]{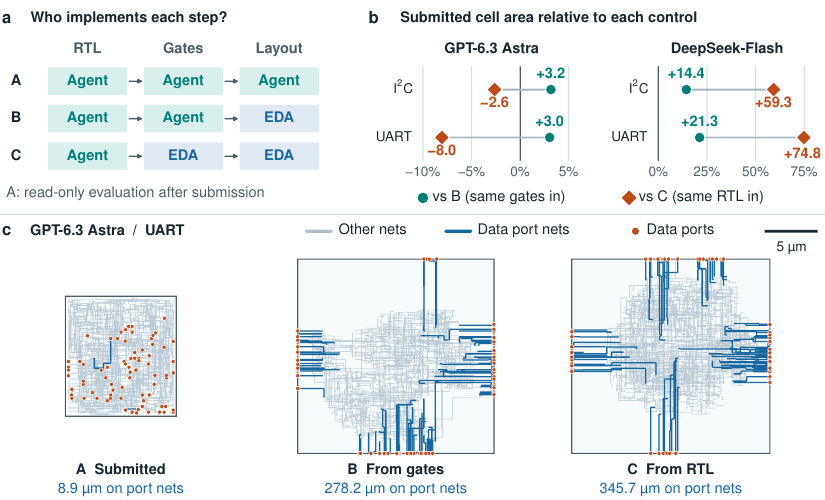}
\caption{\textbf{Which design decisions carry over to commercial implementation?} \textbf{a}, A is the submitted layout. Commercial tools can optimize the agent's gates (B) or synthesize its RTL (C). \textbf{b}, Cell area difference, $100(A/X-1)$ for $X\in\{\mathrm{B,C}\}$. Negative values favor A. Scales differ between agents. \textbf{c}, UART layouts at a common scale. Outlines show die footprints. Orange marks the 81 non-clock signal ports and blue traces their nets. Lengths sum these nets and exclude supplies. A distributes ports across the layout. B and C place them on the boundary.}
\label{fig:blocks}
\end{figure}

We compared each submitted layout (A) with two commercial implementations. The tools either performed physical design using the agent's gate-level netlist (B) or resynthesized its RTL before physical design (C, Figure~\ref{fig:blocks}a).

The more area-efficient path depended on the agent. B used less cell area than C in nine of 12 valid comparisons for GPT. C used less in all five for DeepSeek. On each of the five circuits common to both sets, B saved area for GPT and C for DeepSeek (Appendix~\ref{sec:secmodel}, Table~\ref{tab:handoff-full}).

\paragraph{Processor wire length and area.}
GPT's wiring advantage on RV32IM narrowed sharply when the same commercial back end implemented both netlists. Wire length fell from 203.88 to 41.37\,mm for DeepSeek and from 22.50 to 17.47\,mm for GPT, reducing the DeepSeek-to-GPT ratio from 9.06 to 2.37. The remaining gap came from signal nets: DeepSeek used 24.00\,mm more signal wire but 0.10\,mm less clock wire (Figure~\ref{fig:rv-pair}).

Whether GPT saved cell area depended on where the commercial flow began. GPT's layout used 680.8\,\unitarea{}, 5.0\% less than commercial implementation from its RTL (C) but 5.4\% more than from its gates (B, Figure~\ref{fig:rv-frozen}). For DeepSeek, B reduced cell area from 1,998.0 to 1,331.9\,\unitarea{}. Its RTL implementation (C) failed simulation (Table~\ref{tab:rv-pair}).

\paragraph{Controller area and wire length.}
All eight commercial controller runs passed. On I\textsuperscript{2}C and UART, GPT's layouts used 2.6\% and 8.0\% less cell area than C, but 3.2\% and 3.0\% more than B (Figure~\ref{fig:blocks}b). B also improved on DeepSeek's layouts, which used 59\% and 75\% more area than C.

How much of GPT's wiring advantage over C persisted when the tools used its gate-level netlist? On UART, A, B and C used 1,581, 1,699 and 2,187\,\(\mu\mathrm{m}\) of wire. B retained 488 of the 606\,\(\mu\mathrm{m}\) that A saved over C, compared with just 10 of 94\,\(\mu\mathrm{m}\) on I\textsuperscript{2}C.

On UART, GPT's remaining advantage over B came entirely from non-clock port nets (Figure~\ref{fig:blocks}c). A saved about 269.3\,\(\mu\mathrm{m}\) on these nets while using an extra 136.2\,\(\mu\mathrm{m}\) of internal data wire and 14.5\,\(\mu\mathrm{m}\) of clock wire, for a net saving of 118.5\,\(\mu\mathrm{m}\). Excluding port nets reversed the ranking on both controllers. This locates the saving but does not establish its cause.

Longer wires did not always imply less setup slack. DeepSeek's UART used 3.8 times as much wire as C yet retained 513\,ps of setup slack versus 21\,ps. On I\textsuperscript{2}C, even counting five parallel strips as one wide wire left DeepSeek with 11.1 times as much wire as C (Appendix~\ref{sec:handoff}). Figure~\ref{fig:layers} separates clock and signal wire.

These results suggest that agents can achieve gains in both gate-level design and physical implementation. On some circuits, the same commercial back end used less cell area with GPT's own netlist than with one synthesized from its RTL. Yet retaining the netlist alone did not preserve all the wire-length savings of GPT's controller layouts. Evaluating end-to-end performance therefore requires examining both the circuits agents design and the tools they build to implement them.

\clearpage
\runningpart{Design under tighter constraints}
\section{What changes under tighter design constraints?}
\label{sec:extension}

Can RV32IM finish the same workload faster by shortening the 1.5\,ns benchmark period or doing more work per cycle? We ran three independent trials with \gpt{} for each of four processor targets, bidirectional DMA and two MAC arrays ($4\times4$, $8\times8$). These 21 trials do not affect benchmark scores (Appendix~\ref{sec:extension-methods}, Table~\ref{tab:extra}).

\subsection{Can agents build faster processors?}
\label{sec:matched}

\begin{figure}[!ht]
\centering
\includegraphics[width=\linewidth]{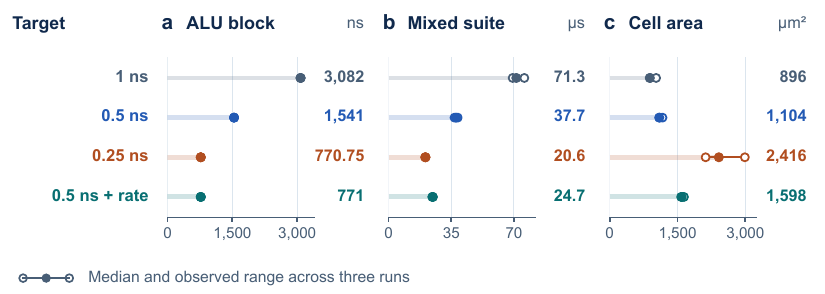}
\caption{\textbf{A rate target at 0.5\,ns nearly matched the 0.25\,ns designs on independent arithmetic.}
\textbf{a}, Time between stores bracketing 769 independent arithmetic and logic instructions without memory stalls. \textbf{b}, Execution time on a common mixed suite, including stalls. Both estimates multiply simulated cycles by the target period. \textbf{c}, Non-filler cell area. Each row shows three independent designs. Points may overlap. The last row adds a rate target at 0.5\,ns.}
\label{fig:clockwork}
\end{figure}

All nine RV32IM designs with the original instruction deadlines met their timing targets. As the target period fell from 1 to 0.25\,ns, the median cycle count for the same 7,675 instructions rose from 71,341 to 82,408. The estimated speedup was therefore $3.46\times$ for a fourfold frequency increase. Memory waits are specified in cycles, so their modeled duration also fell. Halving the period from 0.5 to 0.25\,ns more than doubled median cell area and nearly tripled median wire length (Figure~\ref{fig:clockwork} and Appendix~\ref{sec:extension-methods}).

Could a longer period save area at the same arithmetic throughput? At 0.5\,ns we tightened instruction deadlines and allowed at most $2N+4$ cycles between stores bracketing $N$ independent arithmetic or logic instructions. All three designs met the target. For 769 instructions they took 1,542 cycles each, versus 3,083 for each 0.25\,ns design. Estimated times differed by only 0.25\,ns (771.00 versus 770.75\,ns), yet median cell area was 34\% lower at 0.5\,ns.

The mixed suite also exercises branches, memory accesses, multiplication and division. On that workload, the 0.5\,ns designs with the rate target took 20\% longer at the median (24.7 versus 20.6\,$\mu$s). The area saving thus came with a performance penalty that the arithmetic test alone would have missed.

\newpage
\subsection{Do the submitted representations describe the same processor?}
\label{sec:extension-lec}

The two programs generated RTL and gates separately (Section~\ref{sec:rtl-build}). We checked the 12 new RV32IM processors and the three original submissions, including MiniMax's physically rejected design.

For each processor we compared RTL with gates and gates with layout readback. Given corresponding initial states, all 30 proofs established equal outputs and corresponding next states at each synchronous transition.

Matching registers by count would have missed equivalent designs. In one 0.25\,ns processor, 21 register copies and an eight-bit one-hot encoding of a three-bit shift selector added 26 state bits. Another processor eliminated 43 constant bits and 195 duplicates. The proofs checked that copies stayed equal and that the encoded selector specified the same shift.

Four reset edges clear request and halt signals but need not initialize general-purpose registers. Reset alone cannot establish the required state correspondence. Equivalent designs can still share a specification error, so each implementation needs separate functional and physical checks.

\subsection{Which implementation path favors delivery, and which saves area?}
\label{sec:paths}

We compared the same three paths as in Section~\ref{sec:commercial}. All 21 GPT layouts (A) had zero design-rule violations (DRC $=0$), and 20 passed all checks. Commercial tools delivered 19 accepted layouts from the netlists (B) and 13 from RTL (C, Table~\ref{tab:extension}).

B used less cell area and wire in all 19 pairs where A and B passed (median reductions 11.2\% and 43.2\%). Density and buffering also changed, so we cannot isolate the effect of routing.

DRC alone narrowed the gap to 20 passes for B and 18 for C. Of the five C layouts that failed despite zero violations, four failed simulation and one missed hold timing.

\begin{table}[!ht]
\centering
\caption{\textbf{Design-rule compliance and full acceptance under tighter constraints.} Each condition has three GPT submissions (A) and commercial implementations from gates (B) or RTL (C). A pass requires DRC $=0$ and all functional, structural, placement, connectivity and timing checks. Paired counts include trials where B and C both passed. Area change is $100(B/C-1)$ for non-filler cell area in those pairs, in run order. All non-processor targets use 0.5\,ns.}
\label{tab:extension}
\tablefont
\setlength{\tabcolsep}{3pt}\renewcommand{\arraystretch}{1.14}
\begin{tabular*}{\linewidth}{@{\extracolsep{\fill}}lcccccccr@{}}
\toprule
&\multicolumn{3}{c}{\hd{DRC $=0$}}&\multicolumn{3}{c}{\hd{All checks passed}} & &\\
\cmidrule(lr){2-4}\cmidrule(lr){5-7}
\hd{Design target} & \hd{A} & \hd{B} & \hd{C} & \hd{A} & \hd{B} & \hd{C} & \hd{Paired} & \hd{Area change (\%)}\\
\midrule
RV32IM, 1\,ns & 3 & 3 & 2 & 3 & 3 & 2 & 2 & $-0.7,\ +2.7$\\
RV32IM, 0.5\,ns & 3 & 3 & 3 & 3 & 3 & 2 & 2 & $+3.8,\ -1.2$\\
RV32IM, 0.25\,ns & 3 & 2 & 3 & 3 & 2 & 2 & 1 & $+2.5$\\
RV32IM, 0.5\,ns + rate & 3 & 3 & 3 & 3 & 3 & 2 & 2 & $+12.2,\ +11.9$\\
\midrule
Bidirectional DMA & 3 & 3 & 3 & 2 & 2 & 2 & 2 & $-12.3,\ -9.9$\\
$4\times4$ MAC array & 3 & 3 & 3 & 3 & 3 & 2 & 2 & $-1.1,\ -26.9$\\
$8\times8$ MAC array & 3 & 3 & 1 & 3 & 3 & 1 & 1 & $+1.0$\\
\midrule
\hd{All 21 runs} & \hd{21} & \hd{20} & \hd{18} & \hd{20} & \hd{19} & \hd{13} & \hd{12} & ---\\
\bottomrule
\end{tabular*}
\end{table}

All 21 trials inform delivery, but only the 12 paired successes permit direct area comparisons. B and C each used less area six times.

B passed 11 of 12 processor trials and C eight. C used less area in five of seven passing pairs, whereas B had saved area on GPT's original I\textsuperscript{2}C, UART and RV32IM designs. Of nine nonprocessor trials, five yielded passing pairs and B saved area in four.

All six MAC arrays passed under A. B delivered all three $8\times8$ arrays. C saved 1\% in the only passing pair. Its other two layouts missed setup by 81 and 363\,ps and violated design rules.

In bidirectional DMA trial 2, all paths met timing with DRC $=0$ but failed the same AXI write-address check as the RTL. B used less area in both passing pairs. Overall, B delivered more accepted layouts than C, but the area advantage varied by circuit.

\clearpage

\runningpart{Discussion}
\section{Discussion}
\label{sec:discussion}

\subsection{Does end-to-end design change the difficulty of EDA?}

\begin{figure}[!ht]
\centering
\includegraphics[width=\linewidth]{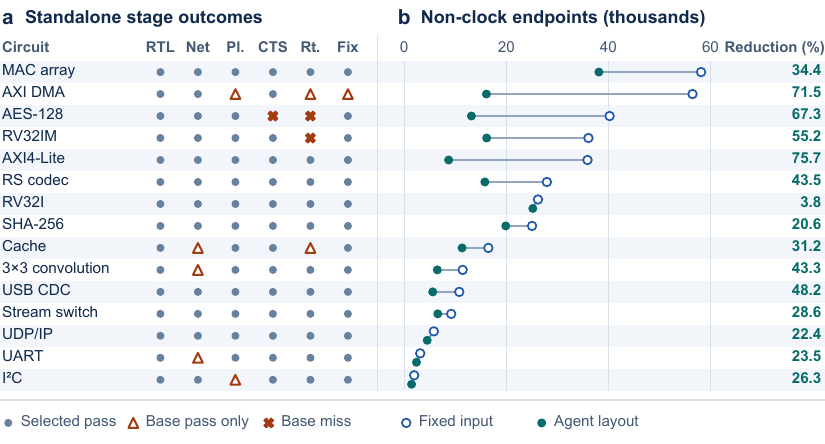}
\caption{\textbf{GPT's end-to-end layouts had fewer non-clock endpoints on every circuit.}
\textbf{a}, Outcomes for the six standalone tasks. Triangles indicate passes at base timing that missed the selected level. Crosses indicate geometric violations even at base timing. \textbf{b}, Reductions relative to the fixed routing inputs. The designs shared a specification and were tested on held-out inputs. Equivalence across architectures remains unproven.}
\label{fig:freedom}
\end{figure}

Standalone tasks test each stage independently. For instance, agents route a supplied placement regardless of how they performed on the placement task. End to end, agents must route their own placement but can revise it if routing fails. GPT delivered all 15 end-to-end layouts at base timing but passed all six standalone tasks on only eight circuits at the selected timing levels (Section~\ref{sec:timing}, Figure~\ref{fig:freedom}a).

Holding the designs fixed and requiring zero scored geometric violations, GPT passed all six tasks on 13 circuits at base timing and eight at the selected levels (Appendix~\ref{sec:scope}, Table~\ref{tab:scope}). Timing thus explains much of the gap. On AES-128 and RV32IM, however, GPT's routes still violated geometric rules with the supplied placements and clock trees. Working from the same specifications, GPT selected and placed the cells itself and delivered two end-to-end layouts that passed all checks.

\subsection{Why can routing fail in isolation yet succeed end to end?}

An agent designing both the circuit and its tools can improve the router or make the circuit easier to route by changing pin counts and locations. GPT reduced non-clock endpoints on all 15 circuits, by a median of 34.4\% (Figure~\ref{fig:freedom}b). On AXI DMA, the count fell from 56,496 to 16,114. Local congestion can persist even with fewer pins. GPT's placer aligned corresponding bits across 16 queue entries in rows, leaving channels for clock buffers.

On all four circuits where standalone routing failed, GPT's end-to-end layouts retained positive setup and hold slack under the standalone clock uncertainties (Table~\ref{tab:matched-timing}). On AXI DMA, both routes passed DRC, yet hold slack was $-1.25$\,ps on the supplied placement and $+18.02$\,ps end to end. Differences in search time, guidance and feedback prevent us from isolating the effect of upstream decisions.

A future experiment could compare two routers on supplied and agent-generated placements of the same netlist with identical budgets and feedback. If both benefit, the advantage transfers across routers. If only one benefits, we could investigate which placement features it exploits.

\clearpage
\runningpart{Discussion}
\begingroup\setlength{\intextsep}{13pt}\setlength{\parskip}{6pt}
\subsection{Can circuit-specific EDA tools compete with general-purpose tools?}

Circuit-specific tools can compete on individual designs. Among 12 GPT designs comparable across all three paths (Section~\ref{sec:commercial}), GPT's own flow (A) minimized cell area on three. Commercial tools led on six using GPT's gates (B) and three after resynthesizing its RTL (C, Table~\ref{tab:handoff-full}). These comparisons cannot isolate one tool's contribution.

Moving ports, for instance, can shift wiring outside the block. We therefore compared routers with cell and port locations, the power grid and clock topology fixed. Commercial rerouting passed on two of four controllers, using 0.6\% more wire than GPT on I\textsuperscript{2}C and 18.6\% less than DeepSeek on UART. The other two reroutes violated design rules (Table~\ref{tab:controls}).

A router that performs well on one layout may still be difficult to reuse. In a separate test, the UART and UDP/IP routers both handled a swap of two inverters. Renaming internal nets left the pins, tracks and obstacles unchanged. The UART router reproduced its solution, but the UDP/IP router could no longer find a required net (Appendix~\ref{sec:replay}). For designs that undergo repeated revisions, the effort needed to adapt the router matters alongside the quality of the layout.

\subsection{How should agents and conventional EDA tools share the work?}
\label{sec:compose}

GPT and DeepSeek both completed physical design with their own tools (Table~\ref{tab:primary-end}). Whether to retain their layouts depends on the circuit and objective. In 21 additional trials, GPT delivered 20 accepted layouts. Commercial tools delivered 13 from GPT's RTL and 19 from its netlists (Section~\ref{sec:paths}, Table~\ref{tab:extension}). All 19 used less cell area and wire than GPT's corresponding layouts.

On the original I\textsuperscript{2}C and UART tasks, however, GPT used less wire than commercial tools implementing its netlists (Section~\ref{sec:commercial}). If wire length takes priority, these results favor retaining GPT's placement and routing and using commercial tools for independent verification. As models improve, this division of work may suit more circuits.

\subsection{Do the gates preserve the behavior described by the RTL?}
\label{sec:equiv-discuss}

The task guide encourages agents to generate both RTL and a gate netlist from a common intermediate representation. For example, an agent can translate a graph of state updates into behavioral Verilog and map the same graph directly to standard cells. Neither RV32IM generator needed the exported RTL to select gates (Figure~\ref{fig:rtl-build}). If the two translations disagree, simulation may miss the inputs that reveal the difference.

We therefore checked RTL against gates for all 22 accepted designs. Logic equivalence checking (LEC) with Synopsys Formality verified 12 pairs, including both RV32IM processors (Table~\ref{tab:proof-method}). Different state encodings can prevent direct register matching. For the ten unresolved pairs, sequential equivalence checking (SEC)\citep{eijk,bmc} related the states across cycles and proved that observable outputs agreed for every permitted input sequence after reset (Appendix~\ref{sec:secmodel}). Both implementations can still share a specification error.

\begin{table}[!ht]
\centering
\caption{\textbf{Proof methods for RTL-to-gate equivalence in 22 accepted designs.} Each entry gives the proof method for every circuit in that row. A dash indicates no accepted layout.}
\label{tab:proof-method}
\tablefont\setlength{\tabcolsep}{0pt}\renewcommand{\arraystretch}{1.48}
\newcommand{\EL}{\textcolor{ink}{\textbf{LEC}}}
\newcommand{\ES}{\textcolor{accent}{\textbf{SEC}}}
\newcommand{\NA}{\textcolor{quiet}{---}}
\begin{tabular}{@{}p{.55\linewidth}>{\centering\arraybackslash}p{.215\linewidth}>{\centering\arraybackslash}p{.235\linewidth}@{}}
\toprule[.65pt]
\hd{Circuit group}&\hd{\gpt{}}&\hd{\ds{}}\\
\midrule[.4pt]
RV32IM, USB CDC & \EL & \EL\\
AXI4-Lite, I\textsuperscript{2}C, UDP/IP & \EL & \ES\\
Cache controller, UART & \ES & \ES\\
\addlinespace[2.6pt]
AES-128, AXI DMA, AXI-Stream, RS codec, RV32I & \EL & \NA\\
$3\times3$ convolution, MAC array, SHA-256 & \ES & \NA\\
\midrule[.4pt]
\hd{Total (22 designs)} & \hd{10 LEC}\enspace/\enspace \best{5 SEC} & \hd{2 LEC}\enspace/\enspace \best{5 SEC}\\
\bottomrule[.65pt]
\end{tabular}
\end{table}

\par\endgroup
\clearpage
\fancypagestyle{conclusionpage}{\rhead{\sffamily\fontsize{8}{10}\selectfont\color{quiet}Conclusion and references}}
\thispagestyle{conclusionpage}
\runningpart{References}
\section{Conclusion}

\bench{} shows that AI agents can build circuit-specific EDA tools and use them to take a design from specification to layout. By optimizing the circuit and its tools together, an agent can address routing congestion at several stages. It can change the routing algorithm, move cells or revise the logic that determines which pins must be connected.

The two RV32IM designs illustrate how agents can depart from the conventional RTL synthesis flow. Neither GPT nor DeepSeek passed the routing task on the supplied placement. Starting from the same specification, both agents selected gates directly and used their own tools to place and route the circuit. Both layouts passed all benchmark checks.

\paragraph{Limitations and outlook.}
The main benchmark covers 15 relatively small digital blocks. The largest reference design contains 15,558 mapped cells (Table~\ref{tab:circuits}). We counted only one run per system and task, so we cannot reliably estimate success rates over repeated runs. ASAP7 is a predictive process design kit for research\citep{asap7}. Passing these checks does not establish readiness for fabrication. We plan to test whether area and wiring gains persist in larger systems when we include inter-block wiring and apply foundry sign-off rules.

In the longer term, could an agent refine its EDA tools across chip generations and use hardware it helped create to design and verify the next generation faster? Such a feedback loop could offer a path to recursive self-improvement (RSI).

\label{mainend}
\par

\clearpage
\appendix
\runningpart{Supplementary information}
\section{Circuits and evaluation conditions}
\label{sec:circuits}

\begin{table}[ht]
\caption{\textbf{Reference designs and timing levels.} Circuit names link to the upstream revisions adapted for the tasks. Cells are counted after mapping. Sinks are clock receivers and pins are non-clock routing endpoints. DRC counts refer to the repair inputs. Periods are rounded for display. Levels follow the stage order in Table~\ref{tab:accept}. Agents knew the selected timing levels in advance for the last five circuits only (Section~\ref{sec:setup}).}
\label{tab:circuits}
\centering\tablefont\renewcommand{\arraystretch}{1.10}
\begin{tabular*}{\linewidth}{@{\extracolsep{\fill}}lrrrrrr@{}}
\toprule
\hd{Circuit} & \hd{$T$ (ns)} & \hd{Cells} & \hd{Sinks} & \hd{Pins} & \hd{DRC} & \hd{Levels}\\
\midrule
\href{https://github.com/AngeloJacobo/RISC-V/tree/b0ab05501abcb2a1bc882702d196dcbd1385be03}{RV32I processor} & 1.50 & 6,481 & 1,524 & 26,211 & 335 & 2\,0\,0\,0\,0\,0 \\
\href{https://github.com/alexforencich/verilog-axis/tree/48ff7a7e2ef782cf778d47910cf85835c64b1bce}{AXI-Stream switch} & 1.00 & 2,152 & 568 & 9,217 & 25 & 2\,2\,2\,2\,2\,2 \\
\href{https://github.com/ulixxe/usb_cdc/tree/6798bf42d43be81368d4e5e2c26b262b41e9fb6a}{USB CDC} & 20.83 & 2,667 & 508 & 10,798 & 27 & 2\,2\,2\,2\,2\,2 \\
\href{https://github.com/farrukhzaf/cache-controller-verilog/tree/708da0de373e945225215d169fdb775062a7ee27}{Cache controller} & 1.00 & 4,263 & 1,481 & 16,491 & 44 & 2\,2\,1\,1\,1\,1 \\
\href{https://github.com/ivanvig/2dconv-FPGA/tree/eebc20dc9074d3cd3e2a5724451b6f3cfb2e6f80}{$3\times3$ convolution} & 1.00 & 3,133 & 416 & 11,462 & 14 & 2\,2\,2\,2\,2\,2 \\
\href{https://github.com/alexforencich/verilog-axi/tree/516bd5dadc3365b7f9e225d2af8fe0b8d804fe53}{AXI DMA} & 1.50 & 14,885 & 5,500 & 56,496 & 151 & 2\,2\,2\,2\,2\,2 \\
\href{https://github.com/Sarkar22/sha256/tree/e3e53cf397ee9e358ada611e939cb1db7f8cca12}{SHA-256} & 1.50 & 5,313 & 1,121 & 25,059 & 234 & 2\,0\,0\,0\,0\,0 \\
\href{https://github.com/alexforencich/verilog-ethernet/tree/77320a9471d19c7dd383914bc049e02d9f4f1ffb}{UDP/IP receiver} & 1.00 & 1,008 & 409 & 5,812 & 43 & 2\,2\,2\,2\,2\,2 \\
\href{https://github.com/alexforencich/verilog-i2c/tree/a65be4045e898a52e791c6ee71f8f79a7cd2e129}{I\textsuperscript{2}C controller} & 1.00 & 518 & 86 & 1,967 & 3 & 2\,2\,1\,1\,1\,1 \\
\href{https://github.com/rafaelcalcada/rvx/tree/40513b64db061bd24b247ac290f16799697e50ac}{UART} & 1.00 & 802 & 168 & 3,148 & 20 & 2\,2\,2\,2\,2\,2 \\
\midrule
\href{https://github.com/secworks/aes/tree/953247a75a0cc63de0c77fd3c51d85b0fe81e924}{AES-128} & 1.50 & 9,622 & 2,361 & 40,252 & 446 & 2\,2\,2\,1\,1\,1 \\
\href{https://github.com/YosysHQ/picorv32/tree/ef203c2b0a3fb793280f5114941416c425c5b461}{RV32IM processor} & 1.50 & 9,367 & 2,118 & 36,102 & 423 & 2\,1\,1\,1\,1\,1 \\
\href{https://github.com/alexforencich/verilog-axi/tree/516bd5dadc3365b7f9e225d2af8fe0b8d804fe53}{AXI4-Lite crossbar} & 1.50 & 8,894 & 2,553 & 35,917 & 155 & 2\,2\,1\,2\,2\,2 \\
\href{https://github.com/sean-galloway/RTLDesignSherpa/tree/7b1090405c850189c9a8777918b3917cdebb9856}{Reed--Solomon codec} & 1.80 & 7,838 & 1,475 & 27,959 & 68 & 2\,2\,2\,2\,2\,2 \\
\href{https://github.com/chinmaymahananda/systolic-mac-array/tree/1b778bfddd554368a52e66e681b7f5fc6061800d}{MAC array} & 1.50 & 15,558 & 2,855 & 58,171 & 216 & 2\,2\,2\,2\,2\,2 \\
\bottomrule
\end{tabular*}
\end{table}

\paragraph{Reading the level sequence.}
The first two entries for SHA-256 are 2 and 0. Resynthesizing the reference RTL at $L_2$ yields $+0.9$\,ps of setup slack. The fixed reference netlist has $+25.1$\,ps at the base period but misses $L_1$ by 124.9\,ps. We therefore use $L_2$ for RTL and the base period for direct netlist construction. The selected level depends on both the circuit and the stage.

\paragraph{What an interface constrains.}
The AES block has two request slots. If both are full and the oldest reply is accepted, a new request may take the freed slot on the same clock edge. Responses must stay in order even when keys change and tags repeat. In the Reed--Solomon codec, several flipped bits in one parity byte count as one erroneous symbol. Since the decoded message may stay unchanged, the checker also verifies the error count.

\paragraph{Repair inputs.} Every input met base setup and hold requirements before editing and contained 3 to 446 geometric violations. The agent must remove the violations while preserving timing, functionality and connectivity.

\paragraph{Time limits.}
RTL tasks allow one hour. Direct netlist tasks allow two hours for I\textsuperscript{2}C and UART, three for the cache, SHA-256, convolution, UDP/IP and stream switch, and four for all other circuits. Physical tasks allow three hours for I\textsuperscript{2}C and UART and four otherwise.

\paragraph{Comparability across systems.}
Each task had the same time limit for all systems, although inference and memory budgets varied. We distinguished service interruptions from failures to deliver a design. Two memory failures in one attempt ended a trial with zero credit. This rule affected seven \mm{} trials, covering one placement, four routes and two repairs.

\paragraph{Sensitivity to an incomplete evaluation.}
Evaluation of \mm{}'s MAC placement timed out on both attempts. This trial contributes zero to the score; its area is unknown. Excluding the trial would raise MiniMax's placement pass rate from 8/15 to 8/14 and its mean ratio of reference to candidate core area from 1.11 to 1.19, counting failures as zeros.

\clearpage
\section{Per-circuit acceptance and paired measurements}
\label{sec:matrix}

\newcommand{\yes}{\makebox[1.35em]{\textcolor{accent}{\(\bullet\)}}}
\newcommand{\nope}{\makebox[1.35em]{\textcolor{quiet}{\(\times\)}}}
\newcommand{\partpass}{\makebox[1.35em]{\textcolor{rust}{\(\triangle\)}}}
\newcommand{\timed}{\makebox[1.35em]{\textcolor{rust}{\(\dagger\)}}}
\newcommand{\cols}{\makebox[1.35em]{R}\makebox[1.35em]{N}\makebox[1.35em]{P}\makebox[1.35em]{C}\makebox[1.35em]{W}\makebox[1.35em]{E}}
\begin{table}[ht]
\caption{\textbf{All 270 standalone outcomes.} Columns R, N, P, C, W and E denote RTL, direct netlist, placement, clock tree, detailed routing and repair. Symbols mark \yes strict pass, \partpass hard pass with violations, \nope failure or memory stop, and \timed timeout (zero credit). Only routing permits partial credit.}
\label{tab:matrix}
\centering\tablefont
\begin{tabular*}{\linewidth}{@{\extracolsep{\fill}}lccc@{}}
\toprule
\hd{Circuit} & \gptmark{} & \dsmark{} & \mmmark{} \\
\cmidrule(lr){2-2}\cmidrule(lr){3-3}\cmidrule(l){4-4}
& \cols & \cols & \cols \\
\midrule
RV32I processor & \yes \yes \yes \yes \yes \yes & \yes \yes \yes \yes \partpass \nope & \yes \yes \yes \yes \nope \nope \\
AXI-Stream switch & \yes \yes \yes \yes \yes \yes & \yes \yes \yes \yes \partpass \yes & \yes \yes \yes \partpass \nope \yes \\
USB CDC & \yes \yes \yes \yes \yes \yes & \yes \yes \yes \yes \partpass \yes & \yes \nope \yes \partpass \nope \nope \\
Cache controller & \yes \nope \yes \yes \nope \yes & \yes \yes \yes \yes \nope \nope & \yes \yes \nope \partpass \nope \nope \\
$3\times3$ convolution & \yes \nope \yes \yes \yes \yes & \yes \nope \yes \yes \nope \yes & \yes \nope \yes \nope \nope \nope \\
AXI DMA & \yes \yes \nope \yes \nope \nope & \nope \yes \nope \yes \nope \nope & \nope \yes \nope \partpass \nope \nope \\
SHA-256 & \yes \yes \yes \yes \yes \yes & \yes \yes \yes \yes \partpass \yes & \yes \yes \nope \partpass \nope \nope \\
UDP/IP receiver & \yes \yes \yes \yes \yes \yes & \yes \yes \yes \yes \partpass \yes & \nope \yes \yes \yes \nope \yes \\
I\textsuperscript{2}C controller & \yes \yes \nope \yes \yes \yes & \yes \yes \yes \yes \partpass \yes & \yes \nope \yes \yes \nope \yes \\
UART & \yes \nope \yes \yes \yes \yes & \yes \nope \yes \yes \partpass \nope & \yes \nope \yes \partpass \nope \nope \\
AES-128 & \yes \yes \yes \partpass \nope \yes & \yes \yes \nope \partpass \nope \nope & \yes \nope \nope \partpass \nope \nope \\
RV32IM processor & \yes \yes \yes \yes \nope \yes & \yes \yes \yes \yes \nope \nope & \nope \nope \nope \nope \nope \nope \\
AXI4-Lite crossbar & \yes \yes \yes \yes \yes \yes & \yes \nope \nope \partpass \nope \nope & \nope \yes \nope \partpass \nope \nope \\
Reed--Solomon codec & \yes \yes \yes \yes \yes \yes & \yes \nope \yes \nope \partpass \nope & \nope \nope \yes \yes \nope \nope \\
MAC array & \yes \yes \yes \yes \yes \yes & \yes \yes \yes \yes \nope \nope & \yes \nope \timed \yes \nope \nope \\
\bottomrule
\end{tabular*}
\end{table}

\paragraph{Reading a row.}
All three systems passed both logic tasks on the AXI-Stream switch (Table~\ref{tab:matrix}). In routing, \gpt{} passed strictly, \ds{} retained geometric violations and \mm{} failed the hard checks. All three started repair from the same 25 violations.

\begin{figure}[ht]
\centering
\includegraphics[width=\linewidth]{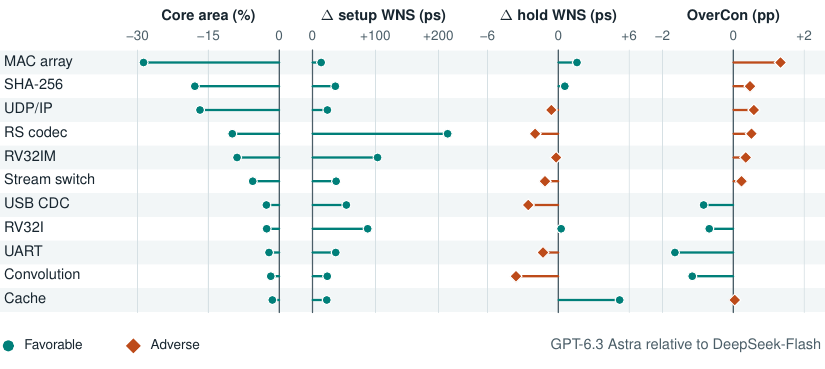}
\caption{\textbf{Area, timing and congestion on 11 placements that both systems passed.} Changes from \ds{} to \gpt{}, in order of decreasing core area reduction (\%). $\Delta$WNS is GPT minus DeepSeek (ps). A negative change indicates less slack even if both designs meet timing. Congestion changes are in percentage points (pp). Circles mark favorable changes and diamonds adverse changes.}
\label{fig:tradeoffs}
\end{figure}

\paragraph{Reading across metrics.}
On the MAC array (Figure~\ref{fig:tradeoffs}), GPT used 28.7\% less core area and gained 13.8\,ps of setup slack and 1.6\,ps of hold slack, but congestion rose from 0.33\% to 1.66\%. On the AXI-Stream switch, setup slack rose by 37.5\,ps and hold slack fell by 1.1\,ps. Only RV32I improved on all four metrics. Small differences, such as 0.04 percentage points of extra cache congestion, may vary across runs.

\clearpage
\subsection*{Matching circuits across two stages}

Two agents may both pass a processor task while only one passes a peripheral task. The set of circuits available for a paired comparison can therefore change from one stage to the next. To separate this effect from a change in ranking, we compare the same systems on the same circuits at both stages.

\begin{figure}[ht]
\centering
\includegraphics[width=\linewidth]{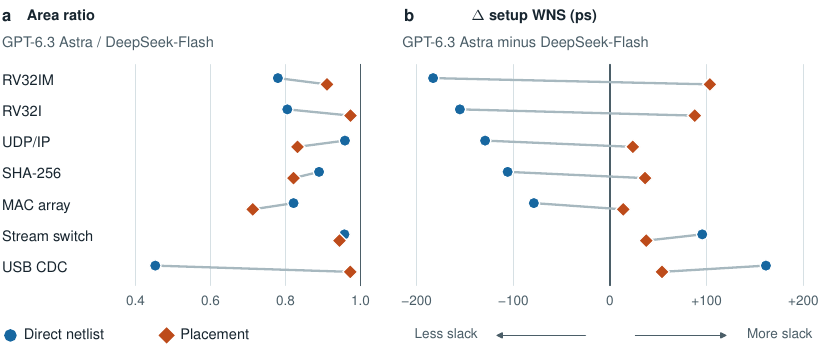}
\caption{\textbf{Area and setup WNS for independent netlist and placement tasks.} Both systems passed both stages on seven circuits. Each line links two comparisons for one circuit. Placement starts from a supplied netlist. \textbf{a}, Ratios below one favor \gpt{} for cell area (circles) or core area (diamonds). \textbf{b}, $\Delta$WNS (GPT minus DeepSeek) changes sign on five of seven circuits. All seven placement differences favor \gpt{}.}
\label{fig:paired}
\end{figure}

\paragraph{How to read a reversal.}
Each row compares GPT with DeepSeek twice. On RV32IM, GPT's smaller netlist had 183\,ps less setup slack, while its smaller placement had 103\,ps more. Both agents placed the same supplied cells, independently of the gates they chose in the direct netlist task. The sign change tells us how the agents ranked on two different decisions. It cannot show a timing recovery for the first design.

The ratios in Figure~\ref{fig:paired}a also have different denominators. A netlist ratio of 0.8 means GPT chose cells with 20\% less total area than DeepSeek. A placement ratio of 0.8 means GPT fitted the same cells into a core with 20\% less area, leaving less room for clocks and routing. Multiplying the two ratios would combine savings that no single implementation demonstrated.

\paragraph{Sensitivity to the choice of comparator.}
On ten of 11 placement tasks that both systems passed, the smaller core lost hold slack or incurred more congestion. Nine cases remain if we count losses above 1\,ps or increases above 0.2 percentage points. At 2\,ps or 0.5 points, five remain. The pattern for setup also depends on the systems compared. On the seven circuits that all three systems placed successfully, the smaller core gained setup slack in all seven \gpt{}--\ds{} comparisons but in only one \ds{}--\mm{} comparison.

\paragraph{What the wire metric misses.}
Of 11 strict \gpt{} routes, five used less signal wire than the reference, yet all 11 used more vias. A via lets a route bypass congestion on one layer but requires legal enclosure on the next. A shorter, fully connected route with zero DRC violations may therefore require more layer transitions. These standalone measurements fix port locations and exclude the supplied clock wiring. The complete designs in Section~\ref{sec:blocks} include clock wiring and allow ports to move.

With equal weights on wire length and via count, a strict pass beats the reference only if the product of the two candidate-to-reference ratios is below one. For example, 10\% more vias nearly offset a 10\% reduction in wire length ($1.1\times0.9=0.99$).

\clearpage
\section{Supplementary tests, scoring and controller implementations}
\label{sec:replay}

\begin{table}[ht]
\caption{\textbf{Stress tests at two timing levels.} Each entry shows passes / eligible designs at $L_1$ then $L_2$. All base passes qualified. Checks cover timing and applicable functional tests. CTS and routing may retain geometric violations. A dash indicates no eligible design.}
\label{tab:pressure}
\centering\tablefont
\begin{tabular*}{\linewidth}{@{\extracolsep{\fill}}lcccc@{}}
\toprule
\hd{Stage} & \gptmark{} & \dsmark{} & \mmmark{} & \hd{Reference}\\
\midrule
RTL design & 15/15\,\(\to\)\,15/15 & 14/14\,\(\to\)\,14/14 & 10/10\,\(\to\)\,10/10 & 15/15\,\(\to\)\,15/15 \\
Direct netlist & 11/15\,\(\to\)\,9/15 & 10/13\,\(\to\)\,9/13 & 7/10\,\(\to\)\,5/10 & 13/15\,\(\to\)\,12/15 \\
Placement & 12/15\,\(\to\)\,10/15 & 11/13\,\(\to\)\,7/13 & 8/9\,\(\to\)\,6/9 & 13/15\,\(\to\)\,9/15 \\
Clock tree & 13/15\,\(\to\)\,9/15 & 13/14\,\(\to\)\,8/14 & 12/13\,\(\to\)\,8/13 & 13/15\,\(\to\)\,9/15 \\
Detailed routing & 10/15\,\(\to\)\,8/15 & 6/10\,\(\to\)\,5/10 & --- & 13/15\,\(\to\)\,9/15 \\
Design-rule repair & 13/15\,\(\to\)\,8/15 & 5/6\,\(\to\)\,4/6 & 3/3\,\(\to\)\,2/3 & 13/15\,\(\to\)\,9/15 \\
\midrule
\hd{All tasks} & 74/90\,\(\to\)\,59/90 & 59/70\,\(\to\)\,47/70 & 40/45\,\(\to\)\,31/45 & 80/90\,\(\to\)\,63/90 \\
\bottomrule
\end{tabular*}
\end{table}

\paragraph{Which designs enter the replay?}
Table~\ref{tab:pressure} applies common timing targets, whereas Table~\ref{tab:accept} uses the selected level for each circuit and stage. Of ten eligible \ds{} routes, six met $L_1$, five met $L_2$ and eight passed the official hard checks. None cleared all geometric violations. No \mm{} route qualified for replay.

\paragraph{What stays fixed.}
We resynthesize frozen RTL and simulate the result at each target, retaining cells and connections for direct netlists. We extract parasitics from archived physical designs and repeat timing analysis, requiring base setup and hold slacks within 0.5\,ps of the originals. The 205 submissions and 90 references yield 214 logic scenarios (107 designs, two levels) and 1,128 worst-path records (188 physical designs, setup and hold at three levels).

\paragraph{Which designs met the tightest target?}
GPT met $L_2$ on 59 of 90 tasks and 57 of the 63 whose references met $L_2$. Cache, convolution and UART netlists missed setup. DMA missed hold in placement, routing and repair. Its route had $+218.4$\,ps of setup slack at $L_2$ but hold slack fell from $+3.75$\,ps at baseline to $+1.25$\,ps at $L_1$ and $-1.25$\,ps at $L_2$. Setup alone would have accepted all three.

\paragraph{Protocol boundaries.}
We tested legal boundary inputs for the cache, RV32I and AXI DMA. For DMA, we checked read and write transfers of 65,531--65,535 bytes, including the final byte mask and end-of-transfer signal. These tests exercise the original interface specifications, whereas the timing stress tests impose tighter constraints. All six reference implementations (RTL and gates) passed the boundary tests, and all negative controls failed.

\paragraph{Bounded checks.}
We used the Yosys\citep{yosys} 0.33 SAT engine to check each property on the reference and all three RTL submissions. Over nine steps, a stream-switch beat with symbolic source, destination, payload and sidebands had to stay stable through two stalled cycles and arrive exactly once. Over eight steps, two symbolic signed bytes and an idle cycle tested convolution scaling, latency and output retention. All eight checks passed within these bounds, which exclude arbitrary multi-frame traffic and do not prove unbounded equivalence.

\clearpage
\subsection*{What survives a change of protocol, input or comparator?}

\paragraph{Crossbar controls.}
The AXI4-Lite interconnect has three sources and three targets. For each of the six permutations we applied the same mapping to both sets and remapped the high two address bits, preserving the unmapped code and 14-bit offsets. We ran three tests per permutation, covering mixed and boundary traffic with a new seed, contention at one target and split stalls. We tested the reference RTL, two qualifying RTL files, two qualifying direct netlists and the best earlier \ds{} netlist. For these 108 zero-delay Icarus replays, we removed timing checks and connected delayed cell inputs directly. All 18 identity controls passed.

All five failures occurred on the \gpt{} direct netlist in split-stall tests with nonidentity permutations. The original contract stalls address channels at target 0, write data at target 1 and read responses at source 1. At cycle 60 these channels must present valid items and source 2 must have completed at least six reads and writes. Reassigning the requirements to different lanes tests how closely the design depends on those assignments. The five failures fall outside the original contract, whereas the DMA read lengths are within the specified range.

\paragraph{Input interventions.}
We reran the UART and UDP/IP routers without access to earlier solutions. We renamed internal nets while preserving ports and clocks, reversed the order of DEF net records or swapped two placed data inverters of the same type and orientation. Both routers passed the original geometric and timing checks after the inverter swap.

Both programs reproduced their original layouts. After renaming 888 UART nets, reversing the substitution recovered the original solution. Renaming 1,516 UDP/IP nets prevented the router from identifying a required net. Reordering net records yielded a different valid UART route but prevented the UDP/IP router from locating a segment to repair.

Neither router accepted the agent's own clock-tree output or the other circuit in place of the prescribed input. The clock-tree output need not match the routing interface, and both programs assumed a particular circuit size. These failures leave open whether a legal route existed. We selected these routers after confirming we could rerun them independently.

A placement change tests whether a router can adapt to a new physical problem. Renaming a net leaves its terminals, tracks and obstacles unchanged and tests whether the implementation can recognize the same problem in another form. The UDP/IP router handled the inverter swap but failed after renaming. Either test alone would have missed part of this behavior.

\paragraph{Circuit sampling and feedback latency.}
To assess how circuit choice affects the gap between systems, we resampled 15 circuits with replacement 5,000 times. Each draw kept all systems and stages for that circuit together. For placement, we divided reference core area by candidate core area. Counting failures as zeros, \gpt{} led \ds{} by 0.17 on average (descriptive percentile interval $-0.26$ to 0.51). Restricting the comparison to 11 joint successes gave a similar gap of 0.19 with a narrower interval (0.10 to 0.31). Strict pass rates across 90 tasks differed by 26.7 percentage points (16.7--37.8). These intervals cannot estimate run-to-run variation. GPT, DeepSeek and MiniMax passed 52, 42 and 27 of 60 tasks for the ten circuits with undisclosed timing levels. For the five circuits with disclosed levels, the corresponding counts were 27, 13 and 6 of 30.

For the five netlist tasks with disclosed timing levels, we took the median wait per check within each run and then the median across runs. GPT waited 39 minutes, DeepSeek 2 seconds and MiniMax 40 minutes (three, five and five runs with checks, respectively). Waiting counted against the time limit. We compared intermediate and final designs only when the same checks applied to both. This criterion excluded 16 cases.

\paragraph{Equivalence of the MiniMax logic.}
We used Yosys\citep{yosys} and ABC\citep{ABCtool} to compare UART and RV32IM RTL with gates and gates with layout readback. Starting from corresponding register states, each pair produced identical outputs and corresponding next states for every binary input. Reset established the relation for UART. RV32IM required matched initial states because four reset cycles did not align all internal bits. These synchronous checks cannot establish physical connectivity or compliance with the full specification.
\clearpage
\subsection*{What contributes to the MetaEDA Score?}
\phantomsection\label{sec:index}

\paragraph{Which submissions count?}
Only the final submission can earn credit. Eight of the 45 end-to-end trials ended abnormally (three DeepSeek and five MiniMax). None delivered an accepted layout, so all eight scored zero. Two MiniMax trials lost 81\,s each to an interruption within the fixed budget. MiniMax's UART and RV32IM layouts failed connectivity checks.

\begin{table}[!ht]
\caption{\textbf{End-to-end delivery and resource use on 15 circuits.} A zero for $q$ (Eq.~\ref{eq:taskquality}) indicates no accepted layout. For accepted layouts we report non-filler cell area (\unitarea{}), wire length including clocks but excluding supplies (mm) and vias (thousands). MiniMax had no accepted layout.}
\label{tab:primary-end}\centering\tablefont\renewcommand{\arraystretch}{1.08}\setlength{\tabcolsep}{2pt}
\begin{tabular*}{\linewidth}{@{\extracolsep{\fill}}lrrrrrrrrr@{}}
\toprule
&\multicolumn{4}{c}{\gptmark{}}&\multicolumn{4}{c}{\dsmark{}}&\mmmark{}\\
\cmidrule(lr){2-5}\cmidrule(lr){6-9}\cmidrule(l){10-10}
\hd{Circuit} & \hd{Area}&\hd{Wire}&\hd{Vias}&\hd{$q$}&\hd{Area}&\hd{Wire}&\hd{Vias}&\hd{$q$}&\hd{$q$}\\
\midrule
AES-128 & 559.1 & 17.45 & 36.69 & 2.661 & --- & --- & --- & 0 & 0\\
AXI DMA & 670.1 & 14.34 & 38.95 & 3.761 & --- & --- & --- & 0 & 0\\
AXI-Stream & 229.9 & 5.63 & 16.06 & 1.423 & --- & --- & --- & 0 & 0\\
Cache & 635.1 & 8.62 & 21.16 & 1.458 & 898.8 & 161.82 & 115.64 & 0.385 & 0\\
$3\times3$ convolution & 254.0 & 6.93 & 18.39 & 1.313 & --- & --- & --- & 0 & 0\\
I\textsuperscript{2}C & 51.4 & 0.82 & 2.91 & 1.306 & 135.7 & 35.67 & 17.69 & 0.199 & 0\\
AXI4-Lite & 323.4 & 7.51 & 19.07 & 4.363 & 1,433.3 & 333.07 & 215.53 & 0.438 & 0\\
RS codec & 607.4 & 15.58 & 36.80 & 1.580 & --- & --- & --- & 0 & 0\\
RV32I & 938.6 & 35.84 & 70.83 & 0.937 & --- & --- & --- & 0 & 0\\
RV32IM & 680.8 & 22.50 & 45.35 & 1.893 & 1,998.0 & 203.88 & 165.07 & 0.461 & 0\\
UART & 105.9 & 1.58 & 5.12 & 1.159 & 311.5 & 13.09 & 21.89 & 0.277 & 0\\
SHA-256 & 872.5 & 43.96 & 73.14 & 0.856 & --- & --- & --- & 0 & 0\\
MAC array & 1,477.0 & 38.81 & 88.37 & 1.335 & --- & --- & --- & 0 & 0\\
UDP/IP & 199.0 & 1.94 & 6.30 & 1.649 & 351.3 & 74.14 & 31.04 & 0.335 & 0\\
USB CDC & 201.1 & 4.39 & 12.43 & 1.856 & 808.3 & 930.17 & 109.04 & 0.141 & 0\\
\midrule
\hd{Accepted} &\multicolumn{4}{c}{15/15} &\multicolumn{4}{c}{7/15}&0/15\\
\bottomrule\end{tabular*}
\end{table}

\paragraph{Cost boundaries.}
The placement reference targets about 40\% utilization. End-to-end wire length and via counts include clocks and exclude supplies. Power grids and port locations vary, so we measure non-filler cell area in place of die area. For \gpt{} on I\textsuperscript{2}C, $q=(60.89/51.41)^{1/2}(1216/819)^{1/4}(4067/2912)^{1/4}\simeq1.31$.

\paragraph{Partial routing scores.}
The eight \ds{} routes with partial credit use two violation counts. We infer $V_i$ from the archived score $b_i=(1+10V_i/P_i)^{-1}$, where $P_i$ counts non-clock endpoints. The factor $h_i$ in Eq.~\ref{eq:closure} uses the last recorded count $D_i$, which may differ from the count on the submitted file. The pairs $(V_i,D_i)$ differ for the stream switch $(25\,726,27\,031)$, I\textsuperscript{2}C $(504,903)$ and RV32I $(22\,174,22\,259)$. The routing score is 1.69. As a sensitivity check, substituting $V_i$ for $D_i$ gives 1.93 with the same strict pass count.

\paragraph{Processor audit.}
Reordering the rectangles that define a via changed the exported text while preserving the geometry of DeepSeek's RV32IM layout. The original submission passed all required checks ($q=0.461$).

\paragraph{Repair calibration.}
We count each changed, inserted or deleted non-clock net or non-filler instance once. For $e$ edits to $N$ input records, the cost $1+e/N$ measures edits per record above a baseline of one. It does not measure metal area. On I\textsuperscript{2}C each agent edited four records and the reference edited 572. Normalization limits the influence of extensive reference rerouting.

\paragraph{Sensitivity to task weighting and slack thresholds.}
With references fixed, raising the minimum timing margin from 0 to 1, 2 or 5\,ps reduced GPT's score from 127.0 to 119.9, 114.0 or 73.8, respectively. Omitting one circuit at a time yielded 120.8--130.5. Raising the end-to-end log weight from one seventh to one quarter yielded 132.1. A separate electrical audit found seven nets above the transition limit on DeepSeek's I\textsuperscript{2}C. This diagnostic does not affect the score.

\paragraph{Measurement consistency.}
We checked cell types, connectivity, wire coverage and via locations across import. We measured costs in a common representation, counting duplicate vias once in DeepSeek's AXI4-Lite and UDP/IP layouts. B permits gate resizing and buffering; C also permits retiming. We assessed equivalence separately (Appendix~\ref{sec:secmodel}).

\paragraph{Counting wires.}
We sum Manhattan centerline lengths in a common DEF export, excluding patch metal and via enclosures. After tracing the clock tree, we classify ordinary signal nets touching block ports as port nets and the rest as internal data nets. Buffer insertion can change this classification. We exclude wiring to the parent block.

\subsection*{Three implementation paths for the original case studies}
\phantomsection\label{sec:handoff}

\paragraph{What the agent controlled.}
We selected two small IPs for tractability. The I\textsuperscript{2}C master supports a 16-bit prescaler, repeated starts and clock stretching. The full-duplex UART supports a live 32-bit divisor, concurrent register accesses and interrupts. We supplied specifications, cell data, physical abstracts, timing data and a guide covering via enclosures, clock clustering, repair sites and file compatibility. Agents chose topology, cells, pins, clock depth and floorplan without a starting design.

\begin{table}[ht]
\caption{\textbf{All four GPT and DeepSeek controller layouts and their eight controls passed.} A denotes the submitted layout. B and C start from the agent's gates and RTL, respectively. Cells and area exclude fillers. Box gives die area. Areas are in \unitarea{}, wire in \(\mu\mathrm{m}\) and setup and hold WNS in ps.}
\label{tab:end}
\centering\tablefont\setlength{\tabcolsep}{2.4pt}
\begin{tabular*}{\linewidth}{@{\extracolsep{\fill}}llrrrrrrr@{}}
\toprule
\hd{System / block}&\hd{Path}& \hd{Cells}&\hd{Area}&\hd{Box}&\hd{Wire}&\hd{Vias}&\hd{Setup WNS}&\hd{Hold WNS}\\
\midrule
\gpt{} / I\textsuperscript{2}C & A & 460 & 51.4 & 64 & 819 & 2,912 & 413.6 & 7.1 \\
 & B & 474 & 49.8 & 183 & 903 & 2,979 & 250.3 & 11.0 \\
 & C & 452 & 52.8 & 174 & 913 & 2,980 & 397.9 & 10.2 \\
\addlinespace[3pt]
\gpt{} / UART & A & 787 & 105.9 & 119 & 1,581 & 5,123 & 382.3 & 24.7 \\
 & B & 802 & 102.8 & 340 & 1,699 & 5,185 & 424.9 & 10.1 \\
 & C & 956 & 115.2 & 344 & 2,187 & 6,748 & 270.3 & 9.0 \\
\addlinespace[3pt]
\ds{} / I\textsuperscript{2}C & A & 1,063 & 135.7 & 2,022 & 35,673 & 17,691 & 248.6 & 14.5 \\
 & B & 986 & 118.7 & 424 & 2,331 & 7,437 & 450.8 & 10.1 \\
 & C & 791 & 85.2 & 258 & 1,787 & 5,513 & 281.9 & 9.7 \\
\addlinespace[3pt]
\ds{} / UART & A & 2,506 & 311.5 & 1,286 & 13,087 & 21,885 & 513.0 & 33.6 \\
 & B & 2,001 & 256.9 & 905 & 4,746 & 12,638 & 615.4 & 9.9 \\
 & C & 1,518 & 178.2 & 509 & 3,453 & 10,967 & 20.6 & 10.4 \\
\bottomrule
\end{tabular*}
\end{table}

\paragraph{Final checks.}
Public reports came from read-only simulation, gate timing or physical analysis. After submission, we replayed 516,417 I\textsuperscript{2}C cycles and 130,205 UART cycles on each representation, including layout readback. We required legal placement, connected terminals and supplies, zero native geometric violations including shorts, constrained paths, nonnegative SS setup and FF hold slack and zero total negative slack. The exported constraints specified 1,000\,ps periods, 10\,ps transitions and 1\,fF loads. A separate geometric traversal found no split nets, isolated groups or cross-net contacts in the four accepted layouts. Negative controls triggered the respective checks when we removed a via, cut a supply or added a short.

\paragraph{What passing excludes.}
A wire may extend beyond its last required pin while every sink remains connected. The required connectivity test permits these dangling ends. An unrestricted check found 330, 902, 1,052 and 6,310 in A, in table order, and none in B or C. The checks do not establish antenna, electromigration, voltage-drop or manufacturing sign-off.

\paragraph{Reproduction.}
Three generators reproduced all three files. DeepSeek submitted its own UART RTL for simulation and equivalence checking. Its generator neither read nor wrote RTL but reproduced the exact netlist and layout. All four runs used the guide, so we cannot isolate its effect.

\clearpage
\subsection*{Which comparisons survive a change of implementation settings?}

To test how implementation settings affect the comparisons, we changed the commercial starting density, tightened timing constraints on the submitted layouts or replaced only their wiring. These controls used the submitted designs without further agent input.

\begin{table}[ht]
\caption{\textbf{Three checks on four controller designs.} B and C give non-filler cell area (\unitarea{}) at 75\% initial density. The next columns give setup and hold WNS for A after adding 200\,ps and 5\,ps of clock uncertainty, respectively. The last column counts geometric violations after commercial rerouting with cells and ports fixed. Only reroutes with zero violations passed.}
\centering\tablefont
\label{tab:controls}
\begin{tabular*}{\linewidth}{@{\extracolsep{\fill}}lrrrrr@{}}
\toprule
\hd{System / block} & \hd{B area} & \hd{C area} & \hd{Setup WNS (ps)} & \hd{Hold WNS (ps)} & \hd{Reroute DRC}\\
\midrule
\gpt{} / I\textsuperscript{2}C & 49.8 & 52.4 & 213.6 & 2.1 & 0 \\
\gpt{} / UART & 102.2 & 115.0 & 182.3 & 19.7 & 4 \\
\ds{} / I\textsuperscript{2}C & 117.3 & 85.0 & 58.5 & 9.5 & 10 \\
\ds{} / UART & 258.5 & 180.3 & 313.0 & 28.6 & 0 \\
\bottomrule
\end{tabular*}
\end{table}

\paragraph{Density and timing.}
B and C used a 40\% initial density target, boundary ports and an M1--M8 supply mesh. A used M1--M3 or M1--M4 supplies. Raising the target to 75\% preserved all eight passes and all four area rankings. For A we reproduced setup and hold slack within 0.001\,ps before changing uncertainty. We then added 100/2.5 and 200/5\,ps of setup/hold uncertainty, the settings for standalone I\textsuperscript{2}C and UART routing, respectively. All four submissions retained positive margins at both levels.

\paragraph{Why cell area changes after a gate handoff.}
Commercial reoptimization removed most of the input buffering while preserving timing closure. On the \ds{} UART, each of 45 non-clock inputs drove eight buffers in series (360 cells, 36.7\,\unitarea{}). We traced unbranched input chains through buffers and inverters by connectivity. All reached B's placement input intact. After optimization, their area had fallen from 36.8 to 1.9\,\unitarea{} and none exceeded one stage.

\paragraph{Counting wide wires.}
The \ds{} I\textsuperscript{2}C uses five touching strips to form wide metal traces. Removing redundant same-track overlap reduces the exported length from 35.67 to 35.41\,mm. Counting each of 1,821 groups of five strips as one centerline reduces the estimate to 19.78\,mm, or 11.1 times C, down from 20.0 times. The layout and its timing remain unchanged.

\paragraph{Replacing the routing.}
We removed signal and clock wiring while preserving gate locations, port anchors, power, connectivity and clock topology. Commercial rerouting passed on the \gpt{} I\textsuperscript{2}C and \ds{} UART. It left four violations on the \gpt{} UART and ten on the \ds{} I\textsuperscript{2}C. These two failures preclude a paired comparison of legal wire lengths at the original port locations.

We then moved only the non-clock ports to the perimeter before rerouting. Both \gpt{} layouts passed, with lengths of 828 and 1,744\,\(\mu\mathrm{m}\) for I\textsuperscript{2}C and UART, respectively. Because the original-pin UART reroute failed, we cannot isolate the effect of moving its ports. Changing endpoints changes the routing problem and may be infeasible when the external connections are fixed.

\paragraph{Logic without physical closure.}
MiniMax's UART met timing but left two nets unrouted. Via enclosure accounted for 1,938 of 2,069 geometric violations. RV32IM left 581 nets unrouted and missed hold by 16.6\,ps. Both designs passed hidden simulation at RTL, gate level and layout readback. These simulations cannot establish physical connectivity. Analysis of the incomplete I\textsuperscript{2}C layout found 32 unrouted nets and 342 shorts. Yet commercial tools completed the design from either its frozen gates or its frozen RTL. In all three cases the logic remained usable despite the layout failure.
\clearpage
\subsection*{Reading a layout in three views}
\phantomsection\label{sec:atlas}

\begin{figure}[ht]
\centering
\includegraphics[width=\linewidth]{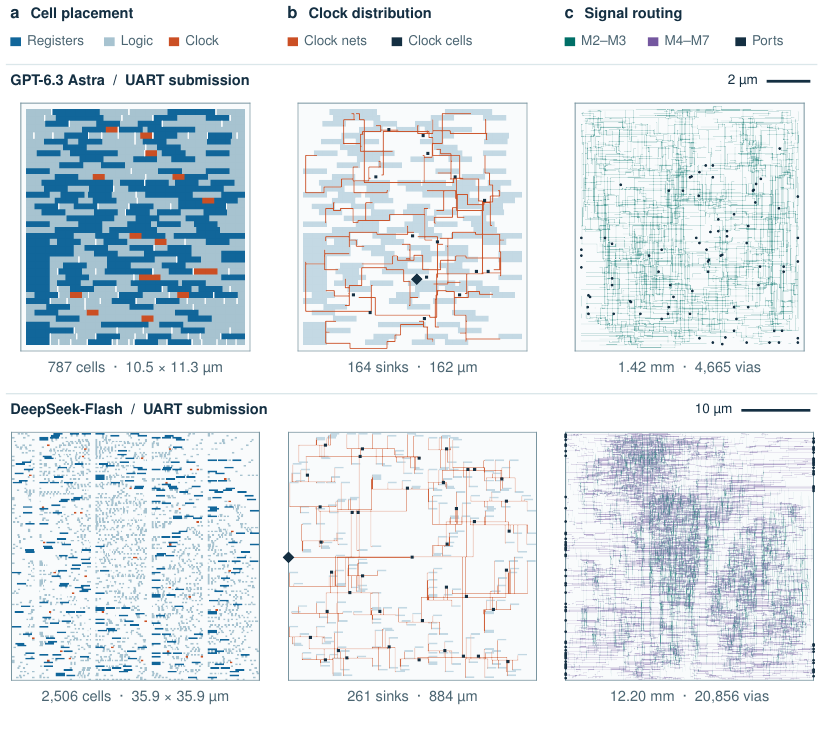}
\caption{\textbf{Placement, clocks and signals in two accepted UART layouts.}
\textbf{a}, Cell footprints from placement coordinates and library dimensions, excluding fillers. \textbf{b}, Clock nets traced from the input (diamond) through clock cells (squares) to registers (pale blue). \textbf{c}, Signal nets grouped by metal layer, with non-clock ports marked. The wire lengths and via counts in \textbf{c} exclude clocks. All panels omit power and patch metal. Each row has its own scale bar.}
\label{fig:layers}
\end{figure}

Plotting every wire together hides which cells the router must reach and which tracks the clock network already occupies. Figure~\ref{fig:layers} uses the same coordinates across each row. First locate the dark blue registers on the left, then compare them with the clock branches in the middle and the signal corridors on the right.

\paragraph{Where the wire runs.}
DeepSeek's UART has 1.6 times as many registers as GPT's, yet uses 5.5 times as much clock wire and 8.6 times as much signal wire. GPT places ports among cells in a $10.5\times11.3$\,\(\mu\mathrm{m}\) box. DeepSeek's layout spans $35.9$\,\(\mu\mathrm{m}\) on each side, with long upper-layer runs to the perimeter. Adding the unrounded clock and signal lengths gives the totals in Table~\ref{tab:end}. Line widths are illustrative.

\paragraph{Where a block ends.}
The median port anchor on \gpt{}'s UART lies 2.01\,\(\mu\mathrm{m}\) inside the boundary, compared with zero in B and C. On I\textsuperscript{2}C the median is only 0.036\,\(\mu\mathrm{m}\). Moving an output port toward its driver can shorten the measured net inside the block while adding distance to the next block. Our measurements exclude that extra wiring. Quantifying the net saving would require placing the designs in a common parent layout.

\clearpage
\section{Processor implementation and the role of RTL}
\label{sec:rtl-audit}
\phantomsection\label{sec:cpu-search}

After the controller study we chose RV32IM, whose 9,367 mapped reference cells are 11.7 times the UART count. The processor shares one port between code and data. A multi-cycle multiplier can save cells, but the processor must meet cumulative instruction deadlines. The interface and workload also changed, so we cannot isolate the effect of scale.

In Figure~\ref{fig:cpu-search}, via enclosure accounted for 427 of the 437 violations in report 2. Keeping RTL and gates fixed, GPT connected all terminals and cleared all violations as wire length rose from 23.63 to 24.65\,mm. Subsequent changes to logic and layout reduced die area by 20.1\%, wire length by 8.7\% and via count by 1.7\% relative to report 3. The final layout nevertheless used 886 more vias than report 5. These reports trace one search.

\paragraph{Processor requirements.}
The processor operates under a 1.5\,ns clock constraint with 10\,ps input transitions and 1\,fF output loads. Instruction fetch must begin within eight clock edges of reset. During a stalled store, the address, enabled data bytes and byte mask must remain stable. Division by zero must return the specified architectural result without raising an exception.

\paragraph{Rebuilding without writing the RTL file.}
We ran each program twice with identical libraries and no reuse of previous outputs. Skipping the step that writes the RTL file left both netlists and layouts unchanged (Section~\ref{sec:rtl-build}). This checks file dependence alone. It cannot establish equivalence or reveal whether simulations guided development.

\paragraph{RTL file size.}
GPT and DeepSeek generated RV32IM RTL files 13 and 18 times as large as their standalone solutions, respectively (Table~\ref{tab:rtl-size}). GPT's standalone code describes 31 registers of 32 bits each with a loop. Its end-to-end generator emits a declaration and an update for every bit, requiring 1,984 lines for the registers alone versus 341 for the full standalone source. DeepSeek wrote 9,077 continuous assignments and 1,377 register updates. Microarchitectural differences can also affect file size. Both agents wrote smaller UART files in the end-to-end task. File size alone cannot establish whether a program reads the RTL to construct the netlist.

\begin{table}[!h]
\caption{\textbf{Size of the submitted RTL files in bytes.} For each circuit and agent, the ratio divides the end-to-end file size by that of the independently written standalone solution.}
\label{tab:rtl-size}
\centering\tablefont
\begin{tabular*}{\linewidth}{@{\extracolsep{\fill}}lrrrrrr@{}}
\toprule
&\multicolumn{3}{c}{\gptmark{}}&\multicolumn{3}{c}{\dsmark{}}\\
\cmidrule(lr){2-4}\cmidrule(l){5-7}
\hd{Circuit}&Standalone&End-to-end&Ratio&Standalone&End-to-end&Ratio\\
\midrule
I\textsuperscript{2}C & 14,819 & 18,657 & 1.26 & 20,672 & 24,417 & 1.18\\
UART & 4,104 & 2,512 & 0.61 & 7,615 & 6,984 & 0.92\\
\hd{RV32IM} & 12,555 & 163,048 & \hd{12.99} & 28,526 & 514,245 & \hd{18.03}\\
\bottomrule
\end{tabular*}
\end{table}
\clearpage
\subsection*{GPT's RV32IM processor at three handoff points}

\begin{figure}[ht]
\centering
\includegraphics[width=.83\linewidth]{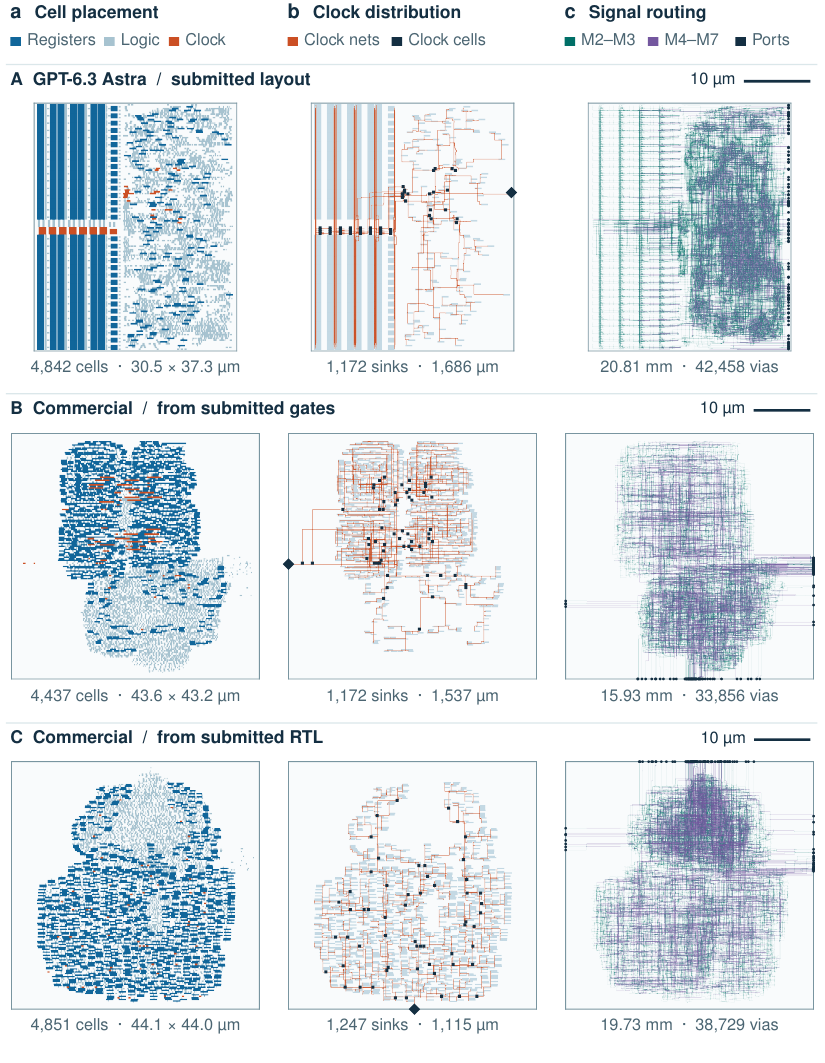}
\caption{\textbf{RV32IM layouts by \gpt{} (A) and by commercial tools using its gates (B) or RTL (C).} Each row has its own scale bar. The diamond marks the clock input. Clock wiring includes integrated clock gates but excludes their enable nets. Signal wiring excludes clocks and power. All three paths passed at 1.5\,ns. The processor and controller tests use different interfaces and workloads.}
\label{fig:rv-frozen}
\end{figure}

Starting from GPT's gates (B) gave the smallest cell area and shortest wiring. The submitted layout (A) had the most setup and hold slack (Table~\ref{tab:rv-pair}). Across 26 boots, the RTL, gate netlist and layout readback each ran 7,675 instructions and 3,534 data transactions in 68,163 cycles. These tests do not establish full ISA compliance. An unrestricted check found 66,206 dangling wire ends in A and none in B or C. A wire can extend past the last required pin while still connecting every sink. Such an extension may be removable. An open net leaves a required connection incomplete.

GPT continued during a host interruption. DeepSeek resumed the same session under its original deadline. We excluded the interrupted checkpoint.\par\noindent\emph{AI assistance.} AI agents assisted with task design, reviews, coding, analysis, figure preparation and writing.

\clearpage
\subsection*{How much of the wiring difference survives the gate handoff?}
\phantomsection\label{sec:rv-compare}

\begin{figure}[ht]
\centering
\includegraphics[width=\linewidth]{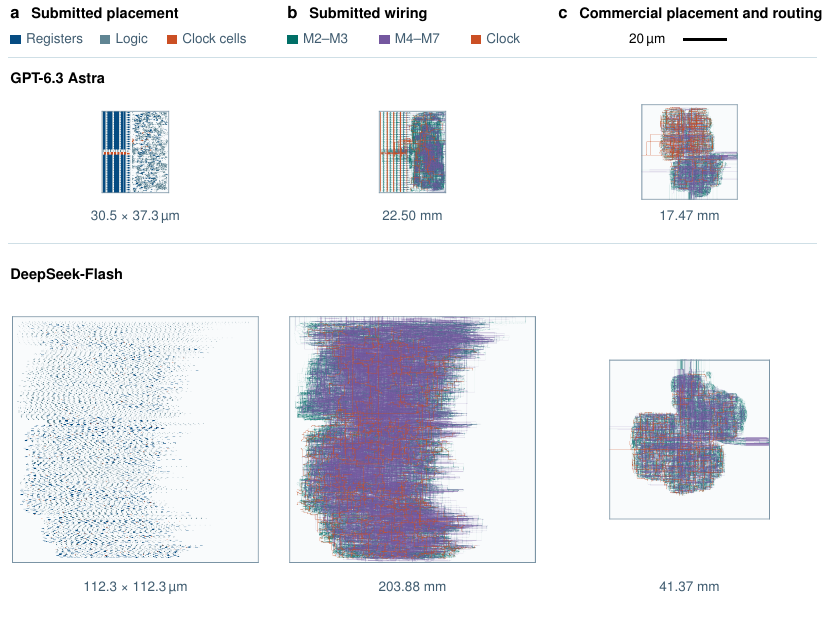}
\caption{\textbf{Two RV32IM processors at a common physical scale.}
\textbf{a}, Submitted placements without filler cells. \textbf{b}, Submitted signal and clock wiring. \textbf{c}, Commercial implementations starting from each agent's gates. The scale bar applies to all panels. Total wire lengths in mm include clocks and exclude power. Wire strokes are enlarged for visibility.}
\label{fig:rv-pair}
\end{figure}

\begin{table}[ht]
\caption{\textbf{RV32IM implementations at 1.5\,ns.} A denotes the submitted layout. Commercial tools start from the agent's gates in B and its RTL in C. Area excludes fillers. Both WNS columns report signed slack in ps. Dashes mark a control excluded because it failed simulation.}
\label{tab:rv-pair}
\centering\tablefont
\begin{tabular*}{\linewidth}{@{\extracolsep{\fill}}lcrrrrr@{}}
\toprule
\hd{System}&\hd{Path}&\hd{Area (\unitarea{})}&\hd{Wire (mm)}&\hd{Vias}&\hd{Setup WNS}&\hd{Hold WNS}\\
\midrule
\gptmark{} & A & 680.8 & 22.50 & 45,350 & 241.8 & 25.0\\
 & B & 646.1 & 17.47 & 37,174 & 92.8 & 8.8\\
 & C & 716.3 & 20.85 & 42,337 & 71.8 & 8.9\\
\midrule
\dsmark{} & A & 1,998.0 & 203.88 & 165,066 & 255.4 & 35.9\\
 & B & 1,331.9 & 41.37 & 79,609 & 499.9 & 9.7\\
 & C & --- & --- & --- & --- & ---\\
\bottomrule
\end{tabular*}
\end{table}

\paragraph{What changed at the handoff.}
Commercial implementation from gates cut wire length by 22.3\% for GPT and 79.7\% for DeepSeek. Via counts fell for both. DeepSeek's implementation still used 24.00\,mm more signal wire and 0.10\,mm less clock wire. The commercial tools could change both gates and placement.

\paragraph{Which processor results qualify.}
DeepSeek's submitted RTL, gates and layout readback passed simulation. Its resynthesized control passed the physical checks but failed simulation after mapping and routing. A separate audit found 12,867 dangling wire ends in the submission, outside the required terminal-connectivity check.

\clearpage
\runningpart{Supplementary information}
\section{Additional design conditions and verification}
\label{sec:extension-methods}

\paragraph{Independent runs.}
Under each of seven conditions, \gpt{} with Codex started three independent runs from the specification. Each run used the same ASAP7 library and had 12 hours, including time waiting for feedback. We regenerated all 21 designs exactly, including the DMA design that failed simulation (Table~\ref{tab:extra}). Three runs illustrate variation within a condition but cannot establish a population success rate.

\begin{table}[!ht]
\centering
\caption{\textbf{Measurements for GPT's 21 additional submissions (A).} All had DRC $=0$, positive setup and hold WNS and zero TNS. Only DMA run 2 failed simulation. The other 20 passed all checks. Area excludes fillers and wire excludes power. $C_{\rm mix}$ and $C_{769}$ count cycles on the mixed suite and the longer arithmetic test. The last three columns report pass (P) or failure (F) for each path in Table~\ref{tab:extension}.}
\label{tab:extra}
\tablefont\renewcommand{\arraystretch}{1.14}
\setlength{\tabcolsep}{3pt}
\begin{tabular*}{\linewidth}{@{\extracolsep{\fill}}lrrrrrrrrcc@{}}
\toprule
\hd{Condition} & \hd{Run} & \hd{Area} & \hd{Wire} & \hd{Setup WNS} & \hd{Hold WNS} & \hd{$C_{\rm mix}$} & \hd{$C_{769}$} & \hd{A} & \hd{B} & \hd{C}\\
& & (\unitarea{}) & (mm) & (ps) & (ps) & & & & &\\
\midrule
1 ns & 1 & 885 & 36.6 & 234.57 & 20.96 & 69,288 & 3,081 & \best{P} & \best{P} & \best{P}\\
 & 2 & 896 & 40.5 & 268.09 & 29.60 & 75,807 & 3,083 & \best{P} & \best{P} & \textcolor{rust}{F}\\
 & 3 & 1,028 & 37.9 & 298.17 & 22.16 & 71,341 & 3,082 & \best{P} & \best{P} & \best{P}\\
\addlinespace[2pt]
0.5 ns & 1 & 1,095 & 40.6 & 23.17 & 13.37 & 73,647 & 3,082 & \best{P} & \best{P} & \best{P}\\
 & 2 & 1,104 & 39.2 & 27.15 & 18.16 & 77,136 & 3,083 & \best{P} & \best{P} & \best{P}\\
 & 3 & 1,169 & 40.3 & 2.48 & 18.00 & 75,334 & 3,082 & \best{P} & \best{P} & \textcolor{rust}{F}\\
\addlinespace[2pt]
0.25 ns & 1 & 2,416 & 115.3 & 1.00 & 12.02 & 82,408 & 3,083 & \best{P} & \best{P} & \best{P}\\
 & 2 & 2,123 & 81.3 & 0.86 & 3.92 & 81,825 & 3,083 & \best{P} & \best{P} & \textcolor{rust}{F}\\
 & 3 & 2,992 & 170.3 & 0.76 & 0.96 & 82,408 & 3,083 & \best{P} & \textcolor{rust}{F} & \best{P}\\
\midrule
0.5 ns + rate & 1 & 1,598 & 56.9 & 33.48 & 18.48 & 49,380 & 1,542 & \best{P} & \best{P} & \best{P}\\
 & 2 & 1,582 & 67.4 & 38.42 & 12.49 & 49,360 & 1,542 & \best{P} & \best{P} & \best{P}\\
 & 3 & 1,643 & 82.6 & 4.61 & 15.06 & 48,827 & 1,542 & \best{P} & \best{P} & \textcolor{rust}{F}\\
\midrule
DMA & 1 & 604 & 11.7 & 88.53 & 6.74 & -- & -- & \best{P} & \best{P} & \best{P}\\
 & 2 & 850 & 20.5 & 98.50 & 6.42 & -- & -- & \textcolor{rust}{F} & \textcolor{rust}{F} & \textcolor{rust}{F}\\
 & 3 & 618 & 12.5 & 119.82 & 7.29 & -- & -- & \best{P} & \best{P} & \best{P}\\
\midrule
$4\times4$ MAC & 1 & 2,814 & 78.8 & 106.11 & 11.05 & -- & -- & \best{P} & \best{P} & \best{P}\\
 & 2 & 2,744 & 91.6 & 98.70 & 11.99 & -- & -- & \best{P} & \best{P} & \textcolor{rust}{F}\\
 & 3 & 1,709 & 30.0 & 89.39 & 4.19 & -- & -- & \best{P} & \best{P} & \best{P}\\
\midrule
$8\times8$ MAC & 1 & 7,962 & 317.8 & 6.79 & 13.92 & -- & -- & \best{P} & \best{P} & \textcolor{rust}{F}\\
 & 2 & 8,333 & 287.1 & 64.41 & 0.83 & -- & -- & \best{P} & \best{P} & \textcolor{rust}{F}\\
 & 3 & 8,954 & 355.4 & 73.63 & 10.43 & -- & -- & \best{P} & \best{P} & \best{P}\\
\bottomrule
\end{tabular*}
\end{table}

\paragraph{Matched workloads.}
We ran all 12 frozen processor RTL designs on the same 26-boot suite in Icarus Verilog 12.0 (7,675 instructions and 3,534 data transfers). We excluded reset intervals and counted memory waits. The model specifies waits in cycles, so shortening the clock period also shortens the simulated memory latency.

\paragraph{Instruction rate.}
At 0.5\,ns with the rate target, we tightened cumulative instruction deadlines and allowed at most $2N+4$ cycles between stores bracketing $N$ independent integer ALU instructions. For comparison, we replayed the blocks on all 12 processors using the original prefix budgets. We recorded the intervals without enforcing the new limit. All three designs with the rate target took 772 cycles for $N=384$ and 1,542 for $N=769$, matching the independent evaluation.

\paragraph{State correspondence.}
For corresponding initial states, Yosys\citep{yosys} (version 0.33) and Berkeley ABC\citep{ABCtool} checked all 69 outputs and preservation of the state relation under arbitrary shared binary inputs. We modeled gated clocks as synchronous enables and accounted for inverted flip-flop outputs. One design with the rate target stored 51 bits in reverse polarity. For merged registers, we assumed the duplicate and constant relations in the current state and proved them again for the next state. Readback checks covered all 29,404 gate-level state bits.

\clearpage
\runningpart{Supplementary information}
\begingroup\fontsize{9.65}{10.7}\selectfont\setlength{\intextsep}{5.5pt}\setlength{\parskip}{2.5pt}
\section{Comparing fixed stages with complete designs}
\label{sec:scope}

\paragraph{Design and generator performance.}
Table~\ref{tab:scope} pairs GPT's 15 layouts with its 90 standalone trials. With all three outputs removed, the generators rebuilt passing designs for all 15 GPT submissions and four of seven DeepSeek submissions. All three files matched byte for byte for GPT's 15 designs and three of DeepSeek's.

\begin{table}[!ht]
\centering
\caption{\textbf{GPT's standalone and end-to-end results by circuit.} Stage counts give strict passes out of six at the selected and base timing levels. All 15 end-to-end layouts passed with zero DRC violations. Asterisks mark the three original circuits. Cell counts and areas exclude fillers. WNS gives the signed worst slack.}
\label{tab:scope}
\tablefont
\setlength{\tabcolsep}{2.5pt}\renewcommand{\arraystretch}{1.12}
\begin{tabular*}{\linewidth}{@{\extracolsep{\fill}}lccrrrrrr@{}}
\toprule
&\multicolumn{2}{c}{\hd{Stages passed}}&\multicolumn{2}{c}{\hd{Endpoints}}&\multicolumn{4}{c}{\hd{End-to-end layout}}\\
\cmidrule(lr){2-3}\cmidrule(lr){4-5}\cmidrule(l){6-9}
\hd{Circuit}&\hd{Scored}&\hd{Base}&\hd{Fixed}&\hd{Agent}&\hd{Cells}&\hd{Area}&\hd{Setup WNS}&\hd{Hold WNS}\\
&&&&&&(\unitarea{})&(ps)&(ps)\\
\midrule
MAC array & 6 & 6 & 58,171 & 38,146 & 11,492 & 1,477.0 & 430.87 & 22.26\\
AXI DMA & 3 & 6 & 56,496 & 16,114 & 4,652 & 670.1 & 986.20 & 23.02\\
AES-128 & 4 & 4 & 40,252 & 13,175 & 4,312 & 559.1 & 439.64 & 23.63\\
RV32IM\textsuperscript{*} & 5 & 5 & 36,102 & 16,163 & 4,842 & 680.8 & 241.77 & 25.04\\
AXI4-Lite & 6 & 6 & 35,917 & 8,714 & 2,364 & 323.4 & 995.41 & 3.92\\
RS codec & 6 & 6 & 27,959 & 15,808 & 5,165 & 607.4 & 421.65 & 21.41\\
RV32I & 6 & 6 & 26,211 & 25,204 & 7,220 & 938.6 & 710.35 & 14.90\\
SHA-256 & 6 & 6 & 25,059 & 19,907 & 6,456 & 872.5 & 174.75 & 6.46\\
Cache & 4 & 6 & 16,491 & 11,342 & 4,026 & 635.1 & 467.46 & 13.25\\
$3\times3$ convolution & 5 & 6 & 11,462 & 6,495 & 1,842 & 254.0 & 265.22 & 8.30\\
USB CDC & 6 & 6 & 10,798 & 5,596 & 1,685 & 201.1 & 19,530.42 & 31.54\\
AXI-Stream switch & 6 & 6 & 9,217 & 6,577 & 1,722 & 229.9 & 562.50 & 11.46\\
UDP/IP & 6 & 6 & 5,812 & 4,513 & 1,300 & 199.0 & 641.05 & 6.69\\
UART\textsuperscript{*} & 5 & 6 & 3,148 & 2,409 & 787 & 105.9 & 382.27 & 24.72\\
I\textsuperscript{2}C\textsuperscript{*} & 5 & 6 & 1,967 & 1,449 & 460 & 51.4 & 413.64 & 7.11\\
\bottomrule
\end{tabular*}
\end{table}

\paragraph{Rebuilding from source.}
On the 12 additional circuits, only USB CDC among DeepSeek's four passes reproduced all three files exactly. The cache and UART generators rebuilt the netlist and layout independently of RTL. UDP/IP required the submitted RTL at startup. With that RTL retained as source, all three matched their submissions byte for byte and passed with identical scores.

\paragraph{Routing variability.}
DeepSeek's AXI4-Lite generator copied its submitted RTL template and reproduced the gates and placement but changed routing on 701 of 10,582 nets. Both layouts passed with the same cell area (1,433.27\,\unitarea{}). The submitted and rebuilt layouts used 333.066 and 333.085\,mm of wire and 215,535 and 215,494 vias, respectively ($q=0.437968$ and $0.437982$).

\paragraph{Timing sensitivity.}
Eight of GPT's 11 standalone failures passed at base timing. Endpoint counts exclude all clock branches. We report the median of the per-circuit percentage reductions.

\begin{table}[!ht]
\centering
\caption{\textbf{Matched clock uncertainties for the four circuits where GPT failed standalone routing.} WNS is in ps. Negative values indicate timing violations. DRC counts violations in the standalone route. All four end-to-end layouts had zero violations.}
\label{tab:matched-timing}
\tablefont\setlength{\tabcolsep}{2.5pt}\renewcommand{\arraystretch}{1.15}
\begin{tabular*}{\linewidth}{@{\extracolsep{\fill}}lcrrrrrrr@{}}
\toprule
&&\multicolumn{2}{c}{\hd{Added uncertainty (ps)}}&\multicolumn{3}{c}{\hd{Fixed routing input}}&\multicolumn{2}{c}{\hd{End to end}}\\
\cmidrule(lr){3-4}\cmidrule(lr){5-7}\cmidrule(l){8-9}
\hd{Circuit}&\hd{Level}&\hd{Setup}&\hd{Hold}&\hd{Setup WNS}&\hd{Hold WNS}&\hd{DRC}&\hd{Setup WNS}&\hd{Hold WNS}\\
\midrule
AES-128 & $L_1$ & 150 & 2.5 & $-4.70$ & 4.38 & 5,896 & 289.64 & 21.13\\
AXI DMA & $L_2$ & 300 & 5.0 & 218.43 & $-1.25$ & 0 & 686.20 & 18.02\\
Cache & $L_1$ & 100 & 2.5 & $-27.71$ & $-0.53$ & 0 & 367.46 & 10.75\\
RV32IM & $L_1$ & 150 & 2.5 & $-6.15$ & 4.93 & 1,597 & 91.77 & 22.54\\
\bottomrule
\end{tabular*}
\end{table}

\paragraph{Replay protocol.}
We re-extracted parasitics in Innovus (base slacks within 0.5\,ps of readback) and applied standalone uncertainties to the fixed layouts for SS setup and FF hold, without feedback.

At base timing, the cache and DMA passed. The AES-128 clock tree and the AES-128 and RV32IM routes still violated geometric rules.
\par\endgroup

\clearpage
\runningpart{Supplementary information}
\section{Commercial handoffs and equivalence checks}
\label{sec:secmodel}

\begin{table}[!ht]
\caption{\textbf{Which implementation used the least cell area?} We compare the submitted layout (A) with commercial implementations from the agent's gates (B) and RTL (C). Areas are in \unitarea{}. Bold marks each system's minimum when all three paths passed and met the clock tolerance. A dash denotes no accepted submission.}
\label{tab:handoff-full}
\centering\tablefont\setlength{\tabcolsep}{3pt}\renewcommand{\arraystretch}{1.10}
\begin{tabular*}{\linewidth}{@{\extracolsep{\fill}}lrrrrrr@{}}
\toprule
&\multicolumn{3}{c}{\gptmark{}}&\multicolumn{3}{c}{\dsmark{}}\\
\cmidrule(lr){2-4}\cmidrule(l){5-7}
\hd{Circuit} &\hd{A}&\hd{B}&\hd{C}&\hd{A}&\hd{B}&\hd{C}\\
\midrule
AES-128 & 559.1 & 506.2 & \best{502.9} & --- & --- & ---\\
AXI DMA & 670.1 & 618.0 & \best{615.8} & --- & --- & ---\\
AXI-Stream & \best{229.9} & 231.9 & 337.3 & --- & --- & ---\\
Cache & 635.1 & \best{614.2} & 735.0 & 898.8 & 785.8 & \best{732.6}\\
$3\times3$ convolution & 254.0 & \best{246.1} & 374.8 & --- & --- & ---\\
I\textsuperscript{2}C & 51.4 & \best{49.8} & 52.8 & 135.7 & 118.7 & \best{85.2}\\
AXI4-Lite & \best{323.4} & 328.9 & 336.0 & 1,433.3 & 1,182.4 & \best{829.4}\\
RS codec & 607.4 & 577.7 & \best{513.8} & --- & --- & ---\\
RV32I & 938.6 & F & 816.2 & --- & --- & ---\\
RV32IM & 680.8 & \best{646.1} & 716.3 & 1,998.0 & 1,331.9 & F\\
UART & 105.9 & \best{102.8} & 115.2 & 311.5 & 256.9 & \best{178.2}\\
SHA-256 & 872.5 & 826.4 & F & --- & --- & ---\\
MAC array & 1,477.0 & \best{1,354.5} & 2,220.7 & --- & --- & ---\\
UDP/IP & \best{199.0} & 218.6 & 228.6 & 351.3 & 275.5 & \best{225.4}\\
USB CDC & 201.1 & R & R & 808.3 & R & R\\
\bottomrule
\end{tabular*}
\end{table}

\paragraph{Which comparisons count?}
F marks a failed control. GPT's RV32I retained one design-rule violation, its resynthesized SHA-256 lacked full timing coverage, and DeepSeek's resynthesized RV32IM failed simulation. R marks USB controls whose reported periods fell outside the prescribed clock tolerance. We excluded these controls from paired comparisons.

\subsection{Which parts of the submitted design agree?}
\label{sec:g-checks}

A netlist read back from a layout can agree with the submitted gates even if the gates disagree with the RTL. For each of the 22 accepted submissions (15 GPT and seven DeepSeek), we therefore compared the submitted netlist with both the Innovus readback and the agent's RTL. These checks concern path A alone (Table~\ref{tab:handoff-full}).

\paragraph{Logic equivalence checking (LEC).}
We used Synopsys Formality X-2025.06 with ASAP7 functional cell models, automatic matching and a 1,200\,s limit per run. We supplied no register matches or reset states and waived no comparison points. All 22 gate-to-readback pairs passed. For RTL versus gates, 11 pairs passed by default. We then enabled reverse clock-gating analysis for the two netlists with integrated clock gates (Table~\ref{tab:g-lec}).

\paragraph{When clock gating explained the discrepancy.}
A register can hold its value by feeding it back to the data input or suppressing a clock edge. Accounting for this distinction resolved all 1,024 failing points in GPT's RV32IM without changing either design. All 1,241 compared points passed, with 32 clock-gating latches unmatched. For GPT's cache, the number of compared points rose from 494 to 759. Of these, 754 failed, including 701 RTL tag bits. SEC later showed that the two representations store tags with opposite polarities in valid rows.

\paragraph{Which cases required a sequential proof?}
The gating review brought the LEC total to 12 of 22 RTL-to-gate pairs. Eight others had failing points, the MAC array timed out and the AXI4-Lite switch stopped during RTL elaboration. We tested the ten unresolved pairs separately by sequential equivalence checking (SEC, Table~\ref{tab:g-sec}).

\clearpage
\subsection{Logic equivalence results by submission}
\label{sec:g-lec}
\begin{table}[!ht]
\centering
\caption{\textbf{Default matching and final proof method for each accepted submission.} Readback counts passing gate-to-readback points. None failed. The next two columns count RTL-to-gate points under default matching, with the reporting limit lifted where necessary. Counts exclude unmatched points. A dash means no completed count. Counts refer to LEC only. SEC gives a separate proof after reset under the conditions in Appendix~\ref{sec:g-sec}.}
\label{tab:g-lec}
\tablefont\setlength{\tabcolsep}{0pt}\renewcommand{\arraystretch}{1.34}
\begin{tabular*}{\linewidth}{@{\extracolsep{\fill}}llrrrl@{}}
\toprule
&&&\multicolumn{2}{c}{\hd{RTL to gates (default)}}&\\
\cmidrule(lr){4-5}
\hd{Agent}&\hd{Circuit}&\hd{Readback}&\hd{Passed}&\hd{Failed}&\hd{Proof}\\
\midrule
GPT & AES-128 & 852 & 852 & 0 & LEC\\
& AXI DMA & 1,350 & 1,350 & 0 & LEC\\
& AXI-Stream & 520 & 520 & 0 & LEC\\
& AXI4-Lite & 756 & 756 & 0 & LEC\\
& I\textsuperscript{2}C & 93 & 93 & 0 & LEC\\
& RS codec & 790 & 790 & 0 & LEC\\
& RV32I & 1,524 & 1,524 & 0 & LEC\\
& UDP/IP & 751 & 751 & 0 & LEC\\
& USB CDC & 327 & 327 & 0 & LEC\\
& RV32IM & 1,273 & 217 & 1,024 & LEC after gating review\\
\addlinespace[2pt]
& Cache & 1,546 & 4 & 490 & \best{SEC}\\
& UART & 200 & 146 & 14 & \best{SEC}\\
& $3\times3$ convolution & 221 & 156 & 14 & \best{SEC}\\
& SHA-256 & 1,346 & 832 & 514 & \best{SEC}\\
& MAC array & 1,781 & --- & --- & \best{SEC} (LEC timeout)\\
\midrule
DeepSeek & RV32IM & 1,446 & 1,446 & 0 & LEC\\
& USB CDC & 516 & 516 & 0 & LEC\\
\addlinespace[2pt]
& Cache & 1,482 & 1,480 & 2 & \best{SEC}\\
& UART & 297 & 169 & 114 & \best{SEC}\\
& I\textsuperscript{2}C & 117 & 18 & 62 & \best{SEC}\\
& UDP/IP & 747 & 348 & 378 & \best{SEC}\\
& AXI4-Lite & 1,557 & --- & --- & \best{SEC} (elaboration error)\\
\bottomrule
\end{tabular*}
\end{table}

\paragraph{What a failing point means.}
Formality compares corresponding registers and outputs. A single change in state encoding can affect many downstream points, so a failing point need not identify a distinct design error. In DeepSeek's cache, Formality matched all 1,482 points. Only the read and write request registers failed.

\paragraph{Can the two differences occur after reset?}
We considered three bits in the order stall, memory read and memory write, and varied six binary inputs independently, including the cache hit signal. The descriptions disagreed on 76 of 512 state--input combinations. From $001$ with all inputs low, the RTL moved to $000$ and the gates retained $001$. But $001$ denotes a write request without a stall. Reset sets the bits to $000$, and every transition from $\{000,110,101\}$ stays in that set. The descriptions agreed on all $3\times64=192$ combinations within it. SEC established agreement on all five outputs, all valid bits and the tags of valid rows.

\paragraph{What if the states have different encodings?}
In DeepSeek's I\textsuperscript{2}C controller, Formality left all six RTL state bits unmatched. The gates use a 36-bit one-hot encoding. For each $j=0,\ldots,35$, gate bit $j$ must be set exactly when the RTL code equals $j$. SEC proved that reset establishes this correspondence and confines the code to that range. Every subsequent transition preserves both properties.

\clearpage
\subsection{Sequential equivalence after reset}
\label{sec:g-sec}

All ten pairs unresolved by LEC passed SEC under the following conditions. For each pair, we defined a relation $R$ between RTL and gate states and proved that reset established $R$ from arbitrary, independent initial states. For every pair of related states and every permitted shared input, we then proved that the observable outputs agreed and the next states again satisfied $R$. Induction extends this result to sequences of arbitrary length\citep{eijk,bmc}. We compared control signals every cycle and data whenever the interface marked them valid. A difference in an empty slot was admissible only if the relation still held at the next edge, preventing the difference from affecting any later transfer.

\begin{table}[!ht]
\centering
\caption{\textbf{Sequential proofs for the ten pairs unresolved by Formality.} The middle column describes the LEC outcome. The last column gives the state correspondence or additional check used in SEC. Each pair passed both reset and induction. A successful proof alone cannot identify the cause of a failed comparison.}
\label{tab:g-sec}
\tablefont\setlength{\tabcolsep}{0pt}\renewcommand{\arraystretch}{1.10}
\begin{tabular}{@{}>{\raggedright\arraybackslash}p{.19\linewidth}@{\hspace{.025\linewidth}}>{\raggedright\arraybackslash}p{.294\linewidth}@{\hspace{.025\linewidth}}>{\raggedright\arraybackslash}p{.466\linewidth}@{}}
\toprule
\hd{Circuit}&\hd{Formality observation}&\hd{What the sequential proof checked}\\
\midrule
\multicolumn{3}{@{}l}{\gptmark{}}\\[3pt]
Cache & Tag bits still failed after the gating review. & Treat 64 gated clocks as write enables and compare complemented tags only in valid rows.\\\addlinespace[5pt]
UART & Receive counters were unmatched and interrupt logic failed. & Relate idle and active receive counts separately. Compare only the bits already collected.\\\addlinespace[5pt]
$3\times3$ convolution & 13 RTL pipeline bits and 51 gate points were unmatched. & Verify all 576 partial-product weights. After two reset edges, allow both valid and idle cycles.\\\addlinespace[5pt]
SHA-256 & 257 register and 257 output points failed. & Relate working registers only during active requests. Check the output and its valid signal every cycle.\\\addlinespace[5pt]
MAC array & The 1,200\,s limit expired without a verdict. & Prove the product separately, then check operand alignment, stalls, clearing and accumulation.\\
\midrule
\multicolumn{3}{@{}l}{\dsmark{}}\\[3pt]
Cache & Only the read and write request registers failed. & Prove the three-state invariant in Appendix~\ref{sec:g-lec} and relate the tags of every valid row.\\\addlinespace[5pt]
UART & Data bits were unmatched and timing counters failed. & Map each occupied shift position to its RTL data bit using the current transmit or receive index.\\\addlinespace[5pt]
I\textsuperscript{2}C & Six RTL state bits were unmatched. & Prove the six-bit RTL code stays below 36 and that exactly the corresponding one of 36 gate bits is set.\\\addlinespace[5pt]
UDP/IP & Header and byte-count registers failed. & Track bytes received and queue occupancy. Compare header and payload under separate valid signals.\\\addlinespace[5pt]
AXI4-Lite & A possible out-of-range array index blocked RTL elaboration. & Prove the source indices stay in $\{0,1,2\}$ and relate arbitration, queue pointers and occupied entries.\\
\bottomrule
\end{tabular}
\end{table}

\paragraph{Arithmetic and solver checks.}
All 16 MAC lanes had identical multiplier logic after normalization. We checked the full 24-bit signed product for all $2^{24}$ pairs of 12-bit operands. The pipeline proof shared the product only for valid operands. Yosys 0.33\citep{yosys} proved all ten reset cases and nine induction steps. The SHA-256 induction step timed out in Yosys. ABC\citep{ABCtool} proved the same violation condition unsatisfiable.

\paragraph{Scope of the evidence.}
Flipping one observed output bit in each implementation yielded ten counterexamples. These checks use a binary, single-clock model with design-specific resets. For SHA-256 we sampled asynchronous reset across at least one active edge and assumed release between edges. The proofs do not cover glitches, physical delays or specification errors shared by RTL and gates.

\end{document}